%% file: main_arxiv.tex
\documentclass[10pt,twocolumn,letterpaper]{article}
\usepackage[pagenumbers]{cvpr}

\input{preamble}
\definecolor{cvprblue}{rgb}{0.21,0.49,0.74}
\usepackage[pagebackref,breaklinks,colorlinks,allcolors=cvprblue]{hyperref}

\patchcmd{\abstract}{\vspace*{12pt}}{\vspace*{6pt}}{}%
  {\PackageError{paper}{Could not adjust the Abstract heading spacing}{Check the abstract definition in cvpr.sty.}}

\title{What Survives the Noise? Latent Diagnostics and Target-Aware Noising}
\author{%
    David Chikovani\quad Kirill Malakhov\quad Ilya Vasiliev\quad Valeria Kobenko\quad Denis Parkhomenko\\[0.3em]
    Kandinsky Lab
}
\hypersetup{%
    pdftitle={What Survives the Noise? Latent Diagnostics and Target-Aware Noising},
    pdfauthor={David Chikovani, Kirill Malakhov, Ilya Vasiliev, Valeria Kobenko, Denis Parkhomenko}
}

\AddToHook{cmd/@maketitle/after}{%
    \begin{minipage}{\textwidth}
        \centering
        \captionsetup{hypcap=false}
        \includegraphics[width=\textwidth]{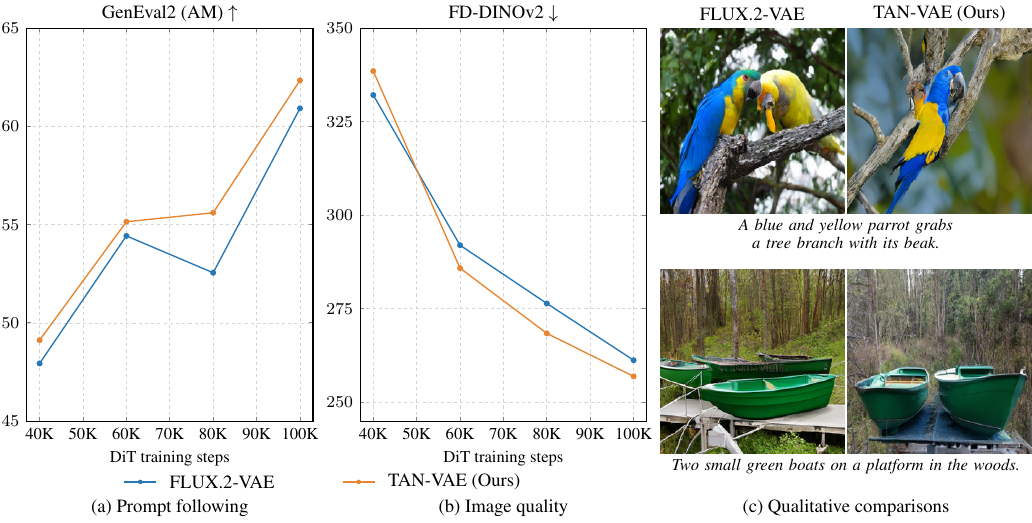}
        \captionof{figure}{\textbf{TAN-VAE improves prompt following and visual quality.}
        Compared with FLUX.2-VAE~\cite{bfl2025flux2}, TAN-VAE achieves (a) stronger prompt following, measured by GenEval2, and (b) better final visual quality, assessed by FD-DINOv2, at the same downstream training budget.
        Both tokenizers are evaluated with text-to-image models trained using NanoGen under the DiffusionBench training protocol~\cite{leng2026diffusionbench}.
        (c) Qualitative comparisons on identical prompts illustrate improved prompt adherence and more coherent object structure with TAN-VAE.}
        \label{fig:teaser}
    \end{minipage}\par\vspace{1em}%
}

\newcounter{arxivSupplementFirstPage}
\pretocmd{\maketitlesupplementary}{%
    \setcounter{page}{\value{arxivSupplementFirstPage}}%
}{}{\PackageError{paper}{Could not preserve supplementary pagination}{Check the supplementary title definition in cvpr.sty.}}

\begin{document}
\maketitle
\input{sec/0_abstract}
\input{sec/0_introduction}
\input{sec/related_work}
\input{sec/1_analysis}
\input{sec/2_method}
\input{sec/4_experiments}
\input{sec/5_conclusion}

\section*{Acknowledgments}
We thank our colleagues at Kandinsky Lab, Vladimir Chernyi and Ilya Trushkin, for their technical assistance.

\input{sec/llm_usage}
{
    \small
    \bibliographystyle{ieeenat_fullname}
    \bibliography{main}
}

\clearpage
\setcounter{arxivSupplementFirstPage}{\value{page}}
\input{sec/X_suppl}

\end{document}

%% file: sec/0_abstract.tex
\begin{abstract}
Learning a variational autoencoder (VAE) for latent diffusion requires balancing faithful reconstruction with representations that are easy to generate.
We analyze how latent spatial structure, spectral power, and semantic robustness relate to generation quality.
The strongest tokenizers in our study share characteristic correlation and spectral profiles, and revisiting REPA-E shows that retaining noisy semantic alignment while removing its full generative branch improves downstream quality.
These insights motivate TAN-VAE (Target-Aware Noising), which assigns stronger corruption to semantic alignment and milder corruption to detail preservation.
The two targets thus impose different robustness requirements on a shared latent representation.
Assigning cleaner inputs to the detail branch improves reconstruction while retaining noise robustness; allocation controls show gains in prompt following and FD-CLIP over shared-noise and semantic-only training.
At 100K generator training steps under DiffusionBench, TAN-VAE outperforms 11 public VAE baselines on GenEval2 (62.35 AM) and both CLIP and DINOv2 Fr\'echet distances.
It also ranks first or second on all reconstruction metrics across two evaluation datasets.
\end{abstract}

%% file: sec/0_introduction.tex
\section{Introduction}
\label{sec:intro}

Latent diffusion models generate images in the compressed space of an autoencoder~\cite{rombach2022ldm,peebles2023dit}.
The tokenizer must preserve enough information for faithful reconstruction while organizing it into a distribution that the generator can learn efficiently.
These requirements need not agree: improving reconstruction can make generation harder~\cite{yao2025reconstruction,skorokhodov2025diffusability}.
Developing a useful tokenizer therefore requires understanding both what its latents retain and their \emph{diffusability}: how readily a diffusion model learns the latent distribution.

We examine this balance through spatial correlations, spectral power, and robustness under latent corruption (\cref{sec:analysis}).
Building on spatial and spectral studies~\cite{singh2025irepa,ning2026spectrum}, our human-preference comparison of 2B text-to-image generators finds that spatial decorrelation tracks visual quality more closely than reconstruction metrics.
Strong tokenizers also share rapid local decorrelation and similar, approximately power-law spectra.
During method development, we use Correlation Decay Slope (CDS) alongside NR-CLIP, which measures image--text alignment after corruption and decoding, to inspect the balance between latent structure and semantic robustness.

The strong representations learned by REPA-E~\cite{leng2025repae} offer a starting point for improving this balance.
REPA-E jointly trains a tokenizer and a diffusion transformer, yet its diffusion loss has no direct gradient to the encoder.
We remove the full generative branch and retain semantic prediction from noisy latents alongside the clean VAE objective.
The resulting tokenizer improves downstream quality in our comparison (\cref{sec:method:supervision}), directing attention to \emph{which information is supervised at each noise level}.

Semantic alignment and image reconstruction place different demands on a corrupted representation.
We hypothesize that assigning reconstruction to milder corruption reduces competition for the noise-resistant components that support semantic prediction.
This motivates \textbf{TAN-VAE} (Target-Aware Noising), which uses stronger corruption for a semantic target and milder corruption for an image-preserving target (\cref{sec:method}).
Controlled comparisons show that milder detail corruption improves reconstruction while retaining noise robustness.
The resulting allocation also improves prompt following and FD-CLIP over shared-noise and semantic-only training, isolating the benefit of matching corruption to the prediction target (\cref{sec:benchmarking:ablation}).

Because ImageNet generation rankings do not reliably transfer to text-to-image quality~\cite{leng2026diffusionbench}, we evaluate with independently trained generators under the public DiffusionBench protocol, prioritizing GenEval2~\cite{kamath2025geneval2} for prompt following and CLIP/DINOv2 feature distances for visual quality (\cref{sec:experiments}).
TAN-VAE surpasses all 11 public VAE baselines on these generation metrics while ranking first or second on every reconstruction metric across two datasets (\cref{tab:benchmarking:main,tab:benchmarking:reconstruction}).
These results support target-dependent corruption as a way to improve the generation--reconstruction balance of learned tokenizers.

%% file: sec/related_work.tex
\section{Related Work}
\label{sec:relatedwork}

\paragraph{Learning diffusion-friendly latents.}
Reconstruction and generation can favor different latent representations.
VA-VAE addresses this tension through alignment with pretrained visual features~\cite{yao2025reconstruction}, while spectral approaches shape latent power and its correspondence to image structure~\cite{skorokhodov2025diffusability,ning2026spectrum}.
REPA~\cite{yu2025repa} supervises diffusion features with frozen image representations; REPA-E~\cite{leng2025repae} extends this alignment to the tokenizer encoder during joint training.
We examine which training components are needed and how corruption should be assigned to semantic and image-preserving targets.

\paragraph{Diagnosing and evaluating diffusability.}
iREPA~\cite{singh2025irepa} relates spatial structure in alignment targets to ImageNet generation FID; iFID~\cite{xu2026ifid} predicts generation FID through interpolated reconstruction.
We instead test latent diagnostics against human preference for 2B text-to-image generators and introduce NR-CLIP to complement spatial correlation with semantic robustness.
DiffusionBench~\cite{leng2026diffusionbench} shows that ImageNet rankings need not transfer to text-to-image generation.
Our evaluation follows its public protocol, adding GenEval2~\cite{kamath2025geneval2} to address drift in prompt-following evaluation and modern feature distances~\cite{stein2023exposing} to assess visual quality alongside reconstruction.

\paragraph{Contemporaneous Work.}
Independently of our work, RoAR-VAE~\cite{yue2026roar} revisits REPA-E through noisy semantic prediction and auxiliary image reconstruction.
The RoAR-VAE training recipe corresponds to our Dual-target (uniform) ablation (\cref{fig:method:cds-nr}).
TAN-VAE focuses on assigning different corruption distributions to these targets, with allocation controls in \cref{sec:benchmarking:ablation}.

%% file: sec/1_analysis.tex
\section{Understanding Latent Diffusability}
\label{sec:analysis}

Frozen-tokenizer diagnostics can guide selection before training a generator for every candidate.
iREPA~\cite{singh2025irepa} relates the spatial structure of external alignment targets to generation FID on ImageNet.
We test these diagnostics on VAE latents in a large-scale text-to-image setting, relating 17 tokenizers to human preference for 2B generators (\cref{sec:analysis_setup,sec:analysis_cds}).
Their spatial and spectral structure then informs the training approach in \cref{sec:method}.

\subsection{Evaluating Tokenizers with 2B Text-to-Image Models}
\label{sec:analysis_setup}

\paragraph{Tokenizers and generators.}
The panel comprises the open FLUX.1 and FLUX.2 VAEs~\cite{bfl2024flux,bfl2025flux2} and 15 checkpoints trained by us, all with $f8$ downsampling and 16--64 latent channels.
Three reference setups are VF~exp, trained in the VA-VAE setup~\cite{yao2025reconstruction}; Recon~exp, trained with reconstruction and KL losses only; and REPA-E~exp, trained in the REPA-E setup~\cite{leng2025repae}.
For each tokenizer, we train a 2B text-to-image DiT based on Kandinsky~5~\cite{arkhipkin2025kandinsky5} from scratch for 200K steps at $256$~px, keeping architecture and data fixed.
Tokenizer details are provided in the supplementary material.

\paragraph{Human preference.}
Annotators compare two generative models on the same prompt, judging visual quality, semantic correctness, and prompt following separately, with ties allowed.
We analyze visual quality through a Bradley--Terry (BT) model~\cite{bradley1952rank} fitted jointly over all 17 checkpoints and report z-scored strengths.
The evaluation protocol is provided in the supplementary material.

\paragraph{Spatial diagnostics.}
Spatial, reconstruction, and linear-probe statistics use frozen tokenizers on 50,000 ImageNet validation images ($256\times256$ center crops); their predictive value is tested against T2I human preference.
Following iREPA~\cite{singh2025irepa}, we treat spatial latent vectors $z_p\in\mathbb R^C$ as a grid and define the correlogram
\begin{equation}
g(\delta)=\mathbb{E}_{p,q}\!\left[\frac{\langle z_p,z_q\rangle}{\Vert z_p\Vert_2\,\Vert z_q\Vert_2}\;\middle|\;\Vert p-q\Vert_1=\delta\right],
\label{eq:correlogram}
\end{equation}
averaged over images, with Manhattan distance $\delta$ and $g(0)=1$.
\emph{Correlation Decay Slope} (CDS) is the negative least-squares slope over $\delta=1,\ldots,8$; higher CDS indicates faster spatial decorrelation.

\paragraph{NR-CLIP: noise resistance of image--text alignment.}
We propose \emph{NR-CLIP} to measure how well caption-relevant content survives latent corruption.
For $N$ image--caption pairs $(x_i,c_i)$, posterior-mean latents $z_i$, and frozen decoder $D_\theta$, we form
\begin{equation}
    z_i(t)=(1-t)z_i+t\sigma_z\epsilon_i,
    \quad \epsilon_i\sim\mathcal{N}(0,I),
    \label{eq:analysis:nr-corruption}
\end{equation}
where $\sigma_z$ is the global latent standard deviation on the evaluation set.
The corrupted latent is decoded directly, without a denoiser.
Let $C(x,c)$ be the CLIP ViT-L/14 image--text score~\cite{radford2021clip}, on the 0--100 scale.
We integrate the mean score over corruption levels:
\begin{equation}
    \begin{aligned}
        \bar C(t)&=\frac{1}{N}\sum_{i=1}^{N} C(D_\theta(z_i(t)),c_i),\\
        \mathrm{NR\text{-}CLIP}&=\int_0^{0.95}\!\bigl[\bar C(t)-b\bigr]\,\mathrm{d}t,
    \end{aligned}
    \label{eq:analysis:nr-clip}
\end{equation}
with fixed $b=10$ for all tokenizers; higher is better.
We use 1,000 pairs from the internal evaluation dataset at $256\times256$ and trapezoidal integration over $t=0,0.05,\ldots,0.95$.

\subsection{Latent Statistics and Human Preference}
\label{sec:analysis_cds}

\begin{figure}[t]
\centering
\includegraphics[width=\linewidth]{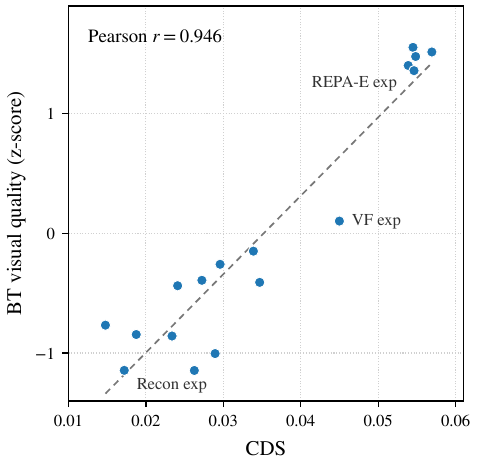}
\caption{\textbf{CDS tracks human preference in 2B text-to-image generation.} Each point represents one of 17 tokenizers and its generator's BT visual-quality score; the dashed line shows a least-squares fit.}
\label{fig:bt_vs_cds}
\end{figure}

\paragraph{CDS correlates with visual quality.}
CDS correlates strongly with human preference in this 2B T2I setting ($r=0.946$; \cref{fig:bt_vs_cds}).
Reconstruction metrics show little association with preference; NR-CLIP, ImageNet linear-probe accuracy~\cite{chen2025maetok}, and LDS (iREPA's local-versus-distant similarity contrast) are more informative but individually correlate less strongly than CDS (\cref{tab:correlations}).

\begin{figure}[!t]
\centering
\includegraphics[width=\linewidth]{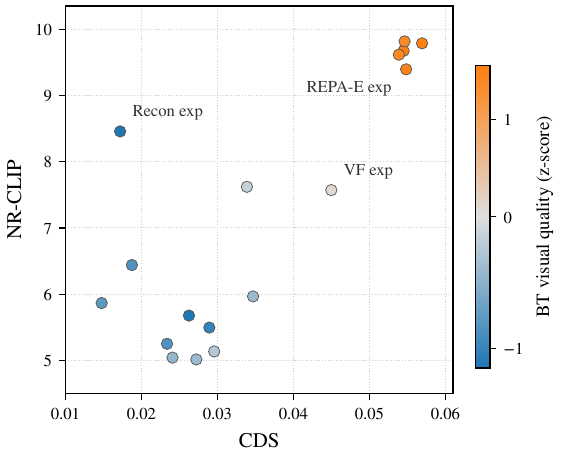}
\caption{\textbf{The highest-rated tokenizers combine high CDS and NR-CLIP.} Color encodes BT visual-quality z-score for the 17 checkpoints: blue is lower, orange higher, and gray zero.}
\label{fig:analysis:cds-nr-bt}
\end{figure}

\begin{table}[t]
\centering
\caption{\textbf{CDS is most strongly associated with human preference.} All correlations use the same 17 generators; reversing rFID's sign makes higher values consistently better.}
\label{tab:correlations}
\footnotesize
\setlength{\tabcolsep}{3pt}
\begin{tabular}{lrr}
\toprule
Statistic & Pearson $r$ & $n$ \\
\midrule
CDS & $\mathbf{0.946}$ & 17 \\
LDS & 0.876 & 17 \\
Linear probe (ImageNet) & 0.789 & 17 \\
NR-CLIP & 0.827 & 17 \\
PSNR & 0.035 & 17 \\
$-$rFID & 0.288 & 17 \\
\bottomrule
\end{tabular}
\end{table}

\paragraph{NR-CLIP complements CDS.}
We find NR-CLIP useful alongside CDS ($r=0.827$): the two strongest checkpoints combine high values of both, whereas Recon~exp retains high NR-CLIP despite low CDS and weak preference (\cref{fig:analysis:cds-nr-bt}).
This motivates their joint use in tokenizer development (\cref{sec:method:diagnostics}).

\subsection{Spatial and Spectral Structure}
\label{sec:analysis_correlogram}
\label{sec:analysis_spectra}

\begin{figure}[t]
\centering
\includegraphics[width=\linewidth]{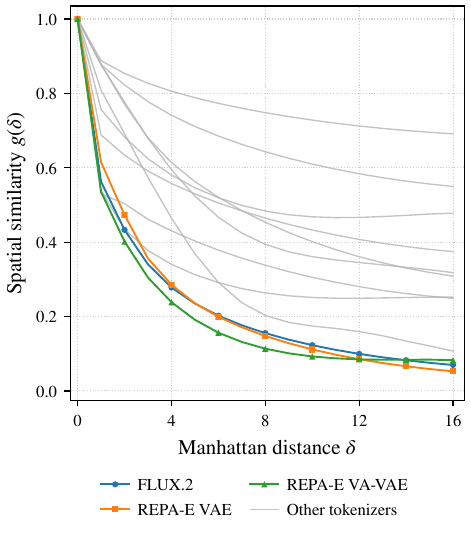}
\caption{\textbf{Similar spatial structure emerges across strong tokenizer architectures.} FLUX.2 and the two open REPA-E models (colored) reach a low long-range plateau compared with most other tokenizers (gray). Distance is measured in latent-grid cells.}
\label{fig:zoo}
\end{figure}

Beyond the CDS slope, FLUX.2 and the two publicly released REPA-E models~\cite{leng2025repae} share rapid local decay and low long-range similarity (\cref{fig:zoo}).
Most other tokenizers retain higher similarity between neighboring positions or at larger distances.
Starting from VF~exp, our REPA-E training approaches this profile within the first 50K steps, with smaller changes thereafter; the training trajectories are provided in the supplementary material.
These dynamics motivate examining the role of REPA-E's training components (\cref{sec:method:supervision}).

\begin{figure}[t]
\centering
\includegraphics[width=\linewidth]{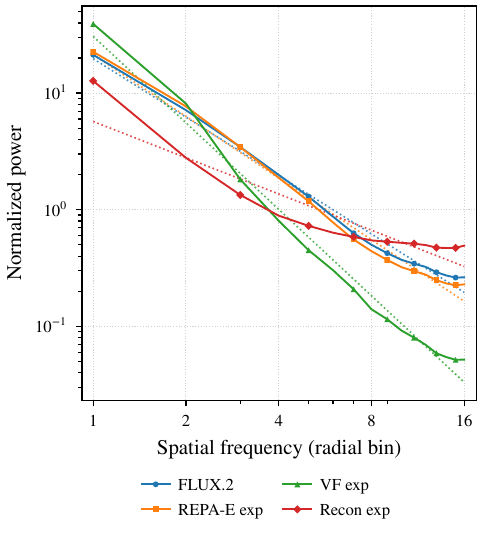}
\caption{\textbf{Strong tokenizers exhibit similar power-law spectra.} Solid curves show radially averaged DCT power, normalized by latent variance after per-map mean removal and DC exclusion. Dotted fits over bins 1--16 make differences in spectral slope and deviations from a power law visible.}
\label{fig:psd}
\end{figure}

The Wiener--Khinchin relation between stationary autocorrelation and power spectral density motivates a complementary spectral view~\cite{wiener1930generalized,khintchine1934korrelationstheorie}.
Following Spectrum Matching~\cite{ning2026spectrum}, we examine radially averaged DCT spectra and power-law fits $S(\omega)\propto|\omega|^{-\alpha}$ (\cref{fig:psd}).
FLUX.2 and REPA-E~exp have similar, approximately power-law spectra, while VF~exp is steeper and Recon~exp reaches a flat high-frequency floor.
This spectral view motivates matching supervision to noise-resistant modes (\cref{sec:method:noise}).

%% file: sec/2_method.tex
\section{TAN-VAE: Learning Latents Across Noise Levels}
\label{sec:method}

\begin{figure*}[!t]
    \centering
    \begin{minipage}[c]{0.69\textwidth}
        \centering
        \includegraphics[width=\linewidth]{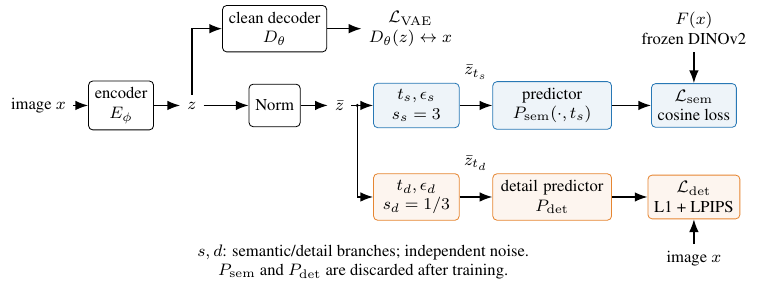}
    \end{minipage}\hfill
    \begin{minipage}[c]{0.29\textwidth}
        \centering
        \includegraphics[width=\linewidth]{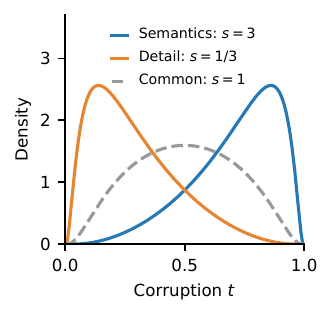}
    \end{minipage}
    \caption{\textbf{TAN-VAE assigns noise levels to match the two learning targets.}
    Stronger corruption encourages noise-robust semantic alignment, while milder corruption supports image-specific detail preservation.
    The two branches use shifted logit-normal distributions (semantics in blue, details in orange) and jointly shape the same latent representation alongside the clean VAE objective.
    Both auxiliary predictors are discarded after training.}
    \label{fig:method:overview}
\end{figure*}

The latent structure and noise robustness identified in \cref{sec:analysis} motivate shaping which information survives corruption.
We first isolate noisy semantic supervision in REPA-E (\cref{sec:method:supervision}) and use CDS and NR-CLIP to guide development (\cref{sec:method:diagnostics}).
We then introduce \textbf{TAN-VAE} (Target-Aware Noising; overview in \cref{fig:method:overview}), assigning different corruption distributions to semantics and details (\cref{sec:method:noise}), and describe its implementation (\cref{sec:method:training}).
Downstream ablations test the resulting allocation (\cref{sec:benchmarking:ablation}).

\subsection{Semantic Supervision without a Full Generator}
\label{sec:method:supervision}

REPA aligns diffusion features with frozen clean-image representations~\cite{yu2025repa}.
REPA-E extends this signal to the VAE encoder while stopping gradients from the diffusion loss at the latent input~\cite{leng2025repae}.
The diffusion objective has no direct encoder gradient, although it can affect tokenizer learning through the shared predictor.
We test whether its full generative branch is required during VAE training.

We retain the first eight time-conditioned blocks and the feature projector, removing the diffusion objective and generation-only blocks.
This \emph{semantic-only} recipe retains the clean VAE objective.
With the same tokenizer training budget and 100K DiT training steps, semantic-only achieves higher GenEval2 and lower FD-CLIP and FD-DINOv2 than REPA-E (\cref{tab:method:semantic-comparison}).
Removing the diffusion objective may allow the shared predictor to focus more directly on noise-robust semantic prediction, motivating this signal as a basis for tokenizer learning.

\begin{table}[t]
    \centering
    \caption{\textbf{Semantic-only training improves downstream quality over REPA-E.}
    Semantic-only uses uniform-noise alignment. Both tokenizers are held fixed in DiffusionBench; scores use 100K-step DiT EMA weights.
    Bold and underlining indicate first and second place.}
    \label{tab:method:semantic-comparison}
    \footnotesize
    \setlength{\tabcolsep}{4pt}
    \begin{tabular}{@{}lccc@{}}
        \toprule
        Tokenizer & GenEval2 AM $\uparrow$ & $\mathrm{FD}_{\mathrm{CLIP}}\downarrow$ & $\mathrm{FD}_{\mathrm{DINOv2}}\downarrow$ \\
        \midrule
REPA-E & \underline{55.41} & \underline{23.873} & \underline{268.416} \\
Semantic-only & \textbf{59.79} & \textbf{22.949} & \textbf{261.112} \\
        \bottomrule
    \end{tabular}
\end{table}

\begin{figure}[!t]
    \centering
    \includegraphics[width=\linewidth]{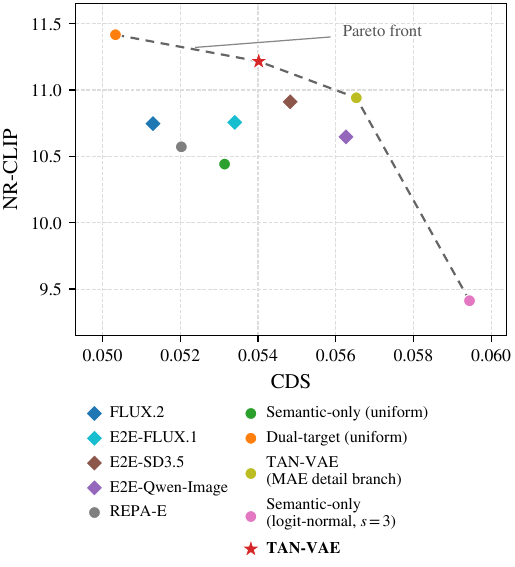}
    \caption{\textbf{Strong tokenizers exhibit a trade-off between CDS and NR-CLIP.}
    Parentheses indicate noise distributions and shifts for Semantic-only and Dual-target.
    Our runs form the empirical Pareto front (dashed).
    A detail target can improve NR-CLIP beyond semantic-only training.}
    \label{fig:method:cds-nr}
\end{figure}

\subsection{CDS and NR-CLIP as Proxy Metrics}
\label{sec:method:diagnostics}

\emph{Dual-target} combines semantic alignment and auxiliary image reconstruction under a shared noise distribution.
\emph{TAN-VAE} assigns different noise distributions to the two targets.
The MAE detail-branch variant replaces image reconstruction with frozen MAE features.

The CDS/NR-CLIP diagnostics of \cref{sec:analysis_cds} guided our exploration of targets and corruption distributions before downstream training, revealing a trade-off among strong checkpoints.
The resulting development runs form the empirical Pareto front among the compared checkpoints (\cref{fig:method:cds-nr}).
We evaluate the contribution of these choices through downstream ablations in \cref{sec:benchmarking:ablation}.

\subsection{Target-Aware Noising for Semantics and Details}
\label{sec:method:noise}

Noise robustness depends on both the power of latent modes and the information they carry about a target.
We therefore assign separate corruption distributions, $p_{\rm sem}$ and $p_{\rm det}$, to the semantic and detail branches:
\begin{equation}
    \begin{aligned}
        \mathcal L_{\rm align}={}&
        \beta_{\rm sem}\mathbb E_{t\sim p_{\rm sem},\epsilon}\mathcal L_{\rm sem}(t,\epsilon)\\
        &+\beta_{\rm det}\mathbb E_{t\sim p_{\rm det},\epsilon}\mathcal L_{\rm det}(t,\epsilon).
    \end{aligned}
    \label{eq:method:alignment}
\end{equation}
For each encoded image, these expectations average over branch-specific noise levels and independent perturbations $\epsilon\sim\mathcal N(0,I)$, estimated by sampling during training.
Stronger corruption in the semantic branch encourages DINOv2 features to remain predictable, while milder corruption in the detail branch preserves image-specific information.

\paragraph{Allocation hypothesis.}
Latent modes are covariance eigenvectors, and their eigenvalues measure signal power.
Under isotropic noise, higher-power modes have higher signal-to-noise ratios, while lower-power modes can still matter for reconstruction.
We hypothesize that strong-noise alignment encourages semantics to remain accessible through noise-resistant modes.
When latent power decreases with spatial frequency, low-frequency components have higher signal-to-noise ratios~\cite{dieleman2024spectral}, suggesting that this supervision favors semantics readable from low frequencies.
Requiring whole-image reconstruction under equally strong corruption may impose competing demands on these modes.
Milder reconstruction noise may relax these demands, allowing lower-power modes to support finer details without requiring them to survive strong corruption.
Additional details are provided in the supplementary material.

\subsection{Training with Target-Dependent Noise}
\label{sec:method:training}

Our method and its controls use the same $f8$, 32-channel convolutional VAE with bottleneck attention, trained from scratch at $256\times256$ using AdamW and effective batch 256.
Full settings, reproduction details, and the ImageNet comparison are provided in the supplementary material.

For image $x$, we sample $z\sim q_\phi(z\mid x)$ from the encoder's approximate posterior and compute $\bar z=\operatorname{Norm}(z)$ with shared channelwise batch normalization without affine parameters.
The clean decoder $D_\theta$ reads $z$ and is trained by the standard reconstruction, perceptual, KL, and adversarial objective $\mathcal L_{\rm VAE}$.
For $j\in\{\mathrm{sem},\mathrm{det}\}$, independently sample
\begin{equation}
    \begin{aligned}
        \bar z_{t_j}&=(1-t_j)\bar z+t_j\epsilon_j,\quad \epsilon_j\sim\mathcal N(0,I),\\
        \operatorname{logit}(t_j)&=\eta_j+\log s_j,\quad \eta_j\sim\mathcal N(0,1).
    \end{aligned}
    \label{eq:method:corruption}
\end{equation}
Here $t=0$ is clean and $t=1$ is pure noise.
We use $s_{\rm sem}=3$ and $s_{\rm det}=1/3$.
These shifts control tokenizer supervision, independently of the downstream generator's training and sampling schedules.

\paragraph{Semantic alignment.}
A time-conditioned eight-block predictor $P_{\rm sem}$ predicts frozen DINOv2-B~\cite{oquab2024dinov2} patch features $F(x)$ from $\bar z_{t_{\rm sem}}$.
We minimize negative cosine similarity averaged over the $N$ spatial patch tokens, indexed by $n$:
\begin{equation}
    \mathcal L_{\rm sem}=-\frac1N\sum_{n=1}^{N}
    \operatorname{cos}\!\left(P_{\rm sem}(\bar z_{t_{\rm sem}},t_{\rm sem})^{[n]},F(x)^{[n]}\right).
    \label{eq:method:feature}
\end{equation}

\paragraph{Detail preservation.}
A second predictor $P_{\rm det}$ reconstructs the clean image from $\bar z_{t_{\rm det}}$ using L1 and LPIPS~\cite{zhang2018lpips} losses.
Our implementation is an independent image decoder, without a Transformer predictor or explicit timestep conditioning.
Its target includes semantics as well as fine detail.
The full training objective combines the clean VAE loss with the alignment loss in \cref{eq:method:alignment}:
\begin{equation}
    \mathcal L=\mathcal L_{\rm VAE}+\mathcal L_{\rm align}.
    \label{eq:method:dual}
\end{equation}
The two auxiliary objectives update the shared encoder and their own predictors; the clean decoder is trained through the clean VAE path.
Both predictors are discarded after training.

\begin{table}[t]
    \centering
    \caption{\textbf{Milder detail corruption improves reconstruction while retaining noise robustness.}
    All variants use semantic shift $3$ and the same tokenizer training budget; a dash denotes no auxiliary detail branch.
    \textbf{Bold}, \underline{underlining}, and \textit{italics} mark the best, second-best, and third-best metric values, respectively.}
    \label{tab:method:nr-reconstruction}
    \footnotesize
    \setlength{\tabcolsep}{3pt}
    \begin{tabular}{@{}lcccc@{}}
        \toprule
        Variant & $s_{\rm det}$ & NR-CLIP $\uparrow$ & LPIPS $\downarrow$ & rFID $\downarrow$ \\
        \midrule
Semantic-only & --- & \textit{9.41} & \textit{0.0319} & \textit{0.618} \\
Dual-target & $3$ & \underline{11.16} & \underline{0.0286} & \underline{0.585} \\
\textbf{TAN-VAE} & $1/3$ & \textbf{11.22} & \textbf{0.0259} & \textbf{0.485} \\
        \bottomrule
    \end{tabular}
\end{table}

\paragraph{Observed reconstruction--robustness balance.}
At fixed semantic shift $3$, adding auxiliary reconstruction with the same shift improves NR-CLIP, LPIPS, and rFID (\cref{tab:method:nr-reconstruction}).
TAN-VAE further improves both reconstruction metrics by lowering only the detail shift from $3$ to $1/3$, while retaining comparable NR-CLIP.
The detail branch thus supports noise robustness as well as reconstruction, and milder detail corruption improves their balance.

%% file: sec/4_experiments.tex
\section{Experiments}
\label{sec:experiments}
\label{sec:benchmarking}

We first describe the evaluation protocol (\cref{sec:benchmarking:metrics}), then compare text-to-image generation and reconstruction quality (\cref{sec:benchmarking:current}) and test the target allocation proposed in \cref{sec:method} through controlled ablations (\cref{sec:benchmarking:ablation}).
Our main VAE training experiments use a common internal training dataset.
An additional comparison with a larger T2I generator is provided in the supplementary material.

\begin{table*}[!t]
    \centering
    \caption{\textbf{TAN-VAE leads on GenEval2 and visual quality while ranking second on the original DiffusionBench aggregate.}
    Public-baseline GenEval, DPG, and GenAI scores are reported by DiffusionBench~\cite{leng2026diffusionbench}; GenEval2, FD, and TAN-VAE scores are measured by us.
    $M_{\rm GE}$ and $M_{\rm GE2}$ are equal-weight means defined in \cref{sec:benchmarking:metrics}.
    \textbf{Bold}, \underline{underlining}, and \textit{italics} mark the best, second-best, and third-best values per column.}
    \label{tab:benchmarking:main}
    \small
    \setlength{\tabcolsep}{4pt}
    \begin{tabular}{@{}l*{9}{c}@{}}
        \toprule
        & \multicolumn{4}{c}{Original DiffusionBench} & \multicolumn{3}{c}{GenEval2-based evaluation} & \multicolumn{2}{c}{Visual quality} \\
        \cmidrule(lr){2-5}\cmidrule(lr){6-8}\cmidrule(lr){9-10}
        Tokenizer & GenEval $\uparrow$ & DPG $\uparrow$ & GenAI $\uparrow$ & $M_{\rm GE}\uparrow$ & AM $\uparrow$ & GM $\uparrow$ & $M_{\rm GE2}\uparrow$ & $\mathrm{FD}_{\mathrm{CLIP}}\downarrow$ & $\mathrm{FD}_{\mathrm{DINOv2}}\downarrow$ \\
        \midrule
SD-VAE-EMA & 0.5780 & 0.8040 & 0.6910 & 69.100 & 52.82 & 9.68 & 67.44 & 28.094 & 306.845 \\
SD-VAE-MSE & 0.6240 & 0.8130 & 0.7010 & 71.267 & 56.24 & 13.16 & 69.21 & 27.543 & 299.509 \\
SDXL-VAE & 0.6170 & 0.8120 & 0.7050 & 71.133 & 56.06 & 11.31 & 69.25 & 26.813 & 305.565 \\
SD3.5-VAE & 0.6400 & 0.8180 & 0.7020 & 72.000 & 56.00 & 11.34 & 69.33 & 26.255 & 293.757 \\
Qwen-Image-VAE & 0.6110 & 0.8020 & 0.7040 & 70.567 & 55.78 & 11.39 & 68.79 & 28.550 & 324.857 \\
FLUX.1-VAE & 0.5590 & 0.7960 & 0.6840 & 67.967 & 51.97 & 9.56 & 66.66 & 29.930 & 321.020 \\
FLUX.2-VAE~\cite{bfl2025flux2} & \textit{0.6750} & 0.8300 & 0.7120 & \textit{73.900} & 57.67 & \textit{14.68} & 70.62 & 23.993 & 273.063 \\
E2E-FLUX.1-VAE & 0.6250 & 0.8230 & 0.7060 & 71.800 & 57.80 & 14.14 & 70.23 & \textit{23.984} & 277.661 \\
E2E-SD3.5-VAE & 0.6370 & \textbf{0.8400} & \underline{0.7150} & 73.067 & \textit{58.61} & 13.46 & \underline{71.37} & 25.993 & \textit{268.478} \\
E2E-Qwen-Image-VAE & \textbf{0.6910} & \textit{0.8350} & \textit{0.7140} & \textbf{74.667} & \underline{58.81} & \underline{14.88} & \textit{71.24} & \underline{22.444} & \underline{260.772} \\
E2E-VAVAE & 0.6320 & 0.8240 & 0.7030 & 71.967 & 57.72 & 14.45 & 70.14 & 29.152 & 300.184 \\
\textbf{TAN-VAE (ours)} & \underline{0.6754} & \underline{0.8387} & \textbf{0.7229} & \underline{74.568} & \textbf{62.35} & \textbf{17.86} & \textbf{72.84} & \textbf{21.216} & \textbf{256.949} \\
\bottomrule
    \end{tabular}
\end{table*}

\subsection{Evaluation Protocol}
\label{sec:benchmarking:metrics}

\paragraph{Why evaluate beyond ImageNet?}
Reconstruction FID need not predict generation FID~\cite{xu2026ifid}, and ImageNet class-conditional rankings do not reliably transfer to text-to-image quality~\cite{leng2026diffusionbench}.
Together with the human-preference analysis in \cref{sec:analysis}, this motivates evaluating prompt following, visual quality, and reconstruction separately.
We use the public DiffusionBench T2I protocol and modern feature distances, which address limitations of Inception FID~\cite{jayasumana2024rethinking,yang2026fdloss}.

\paragraph{Generators and tokenizers.}
We train NanoGen DiTs under the DiffusionBench recipe~\cite{leng2026diffusionbench} with our tokenizers and use released generator checkpoints for public baselines, including the E2E tokenizers released by REPA-E~\cite{leng2025repae}.
Each tokenizer is frozen during generator training, and all comparisons use EMA weights after 100K DiT steps.
We focus on VAE-based tokenizers and exclude REG~\cite{wu2025reg}, which changes DiT training through joint image-latent and semantic-token denoising.

\paragraph{Prompt following.}
We retain GenEval~\cite{ghosh2023geneval}, DPG-Bench~\cite{hu2024ella}, and GenAI-Bench~\cite{lin2024evaluating} for comparison with published DiffusionBench results.
We prioritize GenEval2 AM, evaluated with Soft-TIFA, because Kamath~\etal{}~\cite{kamath2025geneval2} identify drift from human judgments and obscured saturation in the original evaluator; GM is also reported.
$M_{\rm GE}$ is the equal-weight mean of GenEval, DPG, and GenAI after conversion to a 0--100 scale; $M_{\rm GE2}$ replaces GenEval with GenEval2 AM for the same checkpoints.

\paragraph{Visual quality and reconstruction.}
We measure Fr\'echet distances in CLIP and DINOv2 feature spaces~\cite{stein2023exposing}, using paired images and captions from an internal evaluation dataset.
Generation prompts resemble training captions, and reference images cover multiple subcategories; inputs and feature extraction are fixed across tokenizers.
Reconstruction is measured by PSNR, LPIPS~\cite{zhang2018lpips}, and rFID on 2,000 internal images at their stored resolutions and approximately 1700 ImageNet images at $512\times512$~\cite{deng2009imagenet}.
Dataset and evaluator details are provided in the supplementary material.

\subsection{Text-to-Image Generation and Reconstruction}
\label{sec:benchmarking:current}

\paragraph{Prompt following and visual quality.}
TAN-VAE ranks second on the original DiffusionBench aggregate, close to E2E-Qwen-Image-VAE, whose lead comes from GenEval; TAN-VAE scores higher on DPG and GenAI (\cref{tab:benchmarking:main}).
Replacing GenEval with GenEval2 changes the aggregate ranking in favor of TAN-VAE.
It outperforms all 11 public VAE baselines on both GenEval2 scores and both feature distances, extending the gains illustrated in \cref{fig:teaser} beyond FLUX.2.

\paragraph{Reconstruction fidelity.}
The generation gains retain strong reconstruction: TAN-VAE ranks first or second on all six metrics across both datasets (\cref{tab:benchmarking:reconstruction}).
It leads on internal-set PSNR and rFID and ranks second to FLUX.2 on all ImageNet reconstruction metrics.

\begin{table*}[t]
    \centering
    \caption{\textbf{TAN-VAE ranks first or second on every reconstruction metric across both datasets.}
    All tokenizers use the same inputs and preprocessing.
    \textbf{Bold}, \underline{underlining}, and \textit{italics} mark the best, second-best, and third-best values per column.}
    \label{tab:benchmarking:reconstruction}
    \small
    \setlength{\tabcolsep}{7pt}
    \begin{tabular}{@{}lcccccc@{}}
        \toprule
        & \multicolumn{3}{c}{Internal evaluation dataset} & \multicolumn{3}{c}{ImageNet subset ($512\times512$)} \\
        \cmidrule(lr){2-4}\cmidrule(lr){5-7}
        Tokenizer & PSNR $\uparrow$ & LPIPS $\downarrow$ & rFID $\downarrow$ & PSNR $\uparrow$ & LPIPS $\downarrow$ & rFID $\downarrow$ \\
        \midrule
SD-VAE-EMA & 28.45 & 0.0950 & 4.134 & 25.91 & 0.1439 & 4.003 \\
SD-VAE-MSE & 29.55 & 0.0880 & 3.991 & 26.72 & 0.1385 & 4.192 \\
SDXL-VAE & 29.20 & 0.0957 & 4.062 & 26.95 & 0.1413 & 4.223 \\
SD3.5-VAE & 32.20 & 0.0513 & 1.912 & 30.29 & 0.0707 & 1.727 \\
Qwen-Image-VAE & 33.89 & 0.0434 & 2.025 & 30.88 & 0.0639 & 1.808 \\
FLUX.1-VAE & \textit{34.20} & \textit{0.0355} & \textit{1.279} & \textit{32.25} & \textit{0.0415} & \textit{1.057} \\
FLUX.2-VAE~\cite{bfl2025flux2} & \underline{35.80} & \textbf{0.0258} & \underline{0.494} & \textbf{33.78} & \textbf{0.0309} & \textbf{0.605} \\
E2E-FLUX.1-VAE & 33.32 & 0.0378 & 1.739 & 31.36 & 0.0497 & 1.462 \\
E2E-SD3.5-VAE & 32.16 & 0.0500 & 2.319 & 30.13 & 0.0701 & 1.975 \\
E2E-Qwen-Image-VAE & 32.95 & 0.0417 & 1.954 & 30.50 & 0.0593 & 1.802 \\
E2E-VAVAE & 28.63 & 0.1012 & 4.936 & 26.94 & 0.1358 & 3.886 \\
\textbf{TAN-VAE (ours)} & \textbf{35.87} & \underline{0.0259} & \textbf{0.485} & \underline{33.61} & \underline{0.0320} & \underline{0.626} \\
        \bottomrule
    \end{tabular}
\end{table*}

\begin{table*}[!t]
    \centering
    \caption{\textbf{Target-dependent noise improves prompt following across all three allocation controls.}
    All distributions are logit-normal with unit logit standard deviation; semantic-only retains the clean VAE objective.
    \textbf{Bold}, \underline{underlining}, and \textit{italics} mark the best, second-best, and third-best values per metric.}
    \label{tab:benchmarking:controls}
    \small
    \setlength{\tabcolsep}{4pt}
    \begin{tabular}{@{}lccccc@{}}
        \toprule
        Variant & $s_{\rm sem}$ & $s_{\rm det}$ & GenEval2 AM $\uparrow$ & $\mathrm{FD}_{\mathrm{CLIP}}\downarrow$ & $\mathrm{FD}_{\mathrm{DINOv2}}\downarrow$ \\
        \midrule
Dual-target & $3$ & $3$ & \textit{59.56} & 23.231 & 279.644 \\
Semantic-only & $3$ & --- & \underline{59.90} & 26.862 & 289.022 \\
Dual-target & $1$ & $1$ & 57.67 & \underline{21.367} & \textbf{255.363} \\
\midrule
TAN-VAE (MAE detail branch) & $3$ & $1/3$ & 59.23 & \textit{22.893} & \textit{274.267} \\
\textbf{TAN-VAE (decoder detail branch)} & $3$ & $1/3$ & \textbf{62.35} & \textbf{21.216} & \underline{256.949} \\
        \bottomrule
    \end{tabular}
\end{table*}

\subsection{Effect of Target-Dependent Noise}
\label{sec:benchmarking:ablation}

The three controls in \cref{tab:benchmarking:controls} test the detail branch and its noise allocation at a common tokenizer training budget.
They share the architecture, training data, clean VAE objective, normalization, and weights of retained losses.
All downstream evaluations follow \cref{sec:benchmarking:metrics}.

\paragraph{Milder detail corruption.}
Changing $(s_{\rm sem},s_{\rm det})$ from $(3,3)$ to $(3,1/3)$ isolates the detail-noise distribution and improves GenEval2 and both FDs.
Thus, the reconstruction--robustness improvement in \cref{tab:method:nr-reconstruction} also benefits downstream generation.

\paragraph{Contribution of the detail branch.}
Removing auxiliary reconstruction while retaining semantic shift $3$ and the clean VAE objective yields the semantic-only control.
TAN-VAE improves all three downstream metrics, supporting the benefit of adding the detail target under the proposed allocation.

\paragraph{Allocation versus unshifted noise.}
The $(1,1)$ control tests whether gains arise from logit-normal noise alone.
Relative to TAN-VAE, this control has slightly lower FD-DINOv2 but markedly lower GenEval2 AM (57.67 versus 62.35) and higher FD-CLIP.
Across all three controls, TAN-VAE yields the highest GenEval2 and lowest FD-CLIP.

\paragraph{MAE detail target.}
Replacing image reconstruction with frozen MAE features~\cite{he2022mae} retains the $(3,1/3)$ allocation but underperforms the decoder-based variant on all three metrics.
Additional interventions on low-power latent components, which probe the allocation hypothesis in \cref{sec:method:noise}, are provided in the supplementary material.

%% file: sec/5_conclusion.tex
\section{Conclusion}
\label{sec:conclusion}

Our analysis links latent structure to semantic supervision under noise, showing that effective tokenizers can be learned without REPA-E's full generative branch.
TAN-VAE assigns stronger corruption to semantics and milder corruption to details; controlled ablations support improvements in reconstruction--robustness balance and generation.
It outperforms all 11 compared public VAEs on DiffusionBench GenEval2 and both feature distances, ranking first or second on every reconstruction metric across two datasets.
These results support matching corruption to the learning target when training generative tokenizers.

%% file: sec/llm_usage.tex
\section*{LLM Usage Statement}
Generative AI tools were used to draft and edit text, prepare related work and citations, and generate code and figures; the authors reviewed, edited, or approved these outputs.
Assistance with experimental design, execution, and analysis, and with research ideas, hypotheses, claims, and conclusions was limited to refining author-produced content.
The manuscript or substantial portions were shared with OpenAI (ChatGPT/GPT) and Anthropic (Claude) for reviewer-style feedback.
No LLMs or AI tools were used for synthetic data, dataset creation, or annotation.
The authors take full responsibility for all submitted content.

%% file: sec/X_suppl.tex
\clearpage
\setcounter{page}{1}
\maketitlesupplementary
\appendix

\raggedbottom
\setcounter{dbltopnumber}{2}

The supplementary material follows the main paper.
\Cref{sec:supp:analysis} expands the latent diagnostics and human-preference study in \cref{sec:analysis}.
\Cref{sec:supp:method} provides the training configuration and supporting analysis for \cref{sec:method}.
\Cref{sec:supp:experiments} collects evaluation protocols, extended comparisons, and qualitative results for \cref{sec:experiments}.

\section{Latent Diagnostics and Human Preference}
\label{sec:supp:analysis}
\label{sec:appendix_background}

This section details the tokenizer panel and human evaluation, specifies the diagnostic metrics, and extends the correlation and spatial--spectral analyses of \cref{sec:analysis}.

\subsection{Tokenizers and DiT Training}
\label{sec:supp:panel-setup}
\label{sec:appendix_panel}

\Cref{tab:models_full,tab:architectures} give the training recipes and architectures of the 17 checkpoints in \cref{sec:analysis_setup}.
The models trained by us share L1, LPIPS, and KL losses, with additional objectives listed in \cref{tab:models_full}.
Each tokenizer is frozen during the 2B text-to-image generator training described in \cref{sec:analysis_setup}.

The original generator runs use a fixed effective batch size of 8,192 images; the reference configuration uses 128 NVIDIA H100 GPUs.

\begin{table*}[t]
\centering
\caption{\textbf{Training recipes, CDS, and human preference across the tokenizer panel.}
The 17 checkpoints are sorted by CDS; $C$ denotes the number of latent channels.
Full architectural configurations are given in \cref{tab:architectures}.
Eq denotes equivariance regularization~\cite{kouzelis2025eqvae}, VF denotes DINOv2 feature alignment, and GAN denotes adversarial training.
BT quality is the standardized Bradley--Terry score for human-rated visual quality.}
\label{tab:models_full}
\small
\setlength{\tabcolsep}{4pt}
\begin{tabular*}{\textwidth}{@{\extracolsep{\fill}}lcp{9.5cm}rr@{}}
\toprule
VAE & $C$ & Training recipe & CDS & BT quality \\
\midrule
Model~1 & 32 & Semantic-only training; eight-block predictor & 0.0569 & +1.516 \\
REPA-E~exp & 32 & REPA-E joint training; SiT-XL/2 generator; DINOv2-B teacher & 0.0548 & +1.478 \\
FLUX.2~\cite{bfl2025flux2} & 32 & Public pretrained weights & 0.0546 & +1.360 \\
Model~2 & 32 & REPA-E training; bottleneck attention & 0.0545 & +1.554 \\
Model~3 & 32 & Distillation; frozen FLUX.2 teacher & 0.0539 & +1.403 \\
VF~exp & 32 & VF loss & 0.0450 & +0.103 \\
FLUX.1~\cite{bfl2024flux} & 16 & Public pretrained weights & 0.0347 & -0.410 \\
Model~4 & 64 & VF loss; Eq & 0.0339 & -0.149 \\
Model~5 & 16 & Base VAE recipe & 0.0296 & -0.259 \\
Model~6 & 16 & Extended Eq pretraining; GAN fine-tuning & 0.0289 & -1.005 \\
Model~7 & 16 & Eq pretraining; GAN fine-tuning & 0.0272 & -0.392 \\
Model~8 & 32 & VF loss; Eq & 0.0263 & -1.146 \\
Model~9 & 16 & GAN fine-tuning of Model~10 & 0.0241 & -0.438 \\
Model~10 & 16 & Eq pretraining; no GAN & 0.0234 & -0.858 \\
Model~11 & 32 & Eq pretraining; GAN fine-tuning & 0.0188 & -0.845 \\
Recon~exp & 32 & Reconstruction and KL only & 0.0172 & -1.145 \\
Model~12 & 16 & GAN training; asymmetric encoder & 0.0148 & -0.767 \\
\bottomrule
\end{tabular*}

\end{table*}

\subsection{Human Evaluation Protocol and Ethics}
\label{sec:appendix_human_ethics}

Fifteen internal annotators evaluated 23 unique prompts, selected to cover diverse scenarios and grouped into categories.
Each side-by-side (SBS) comparison displayed the prompt and two generated images, with model identities hidden.
Annotators judged prompt following, visual quality, and semantic coherence separately, choosing the left image, the right image, or a tie for each criterion.

The original panel comprised 13 checkpoints, including FLUX.2, which were compared with one another.
Four additional checkpoints were evaluated primarily against FLUX.2, linking them to the same preference scale.
This nonuniform allocation was intended to focus annotation effort on resolving differences among similarly strong models, rather than on comparisons with clear quality gaps.

The 17-checkpoint analysis in \cref{sec:analysis_cds} uses 6,076 visual-quality judgments from 48 sets of SBS comparisons.
Each set compares one pair of generators and contains 48--261 judgments; 61\% of all judgments are ties.

We fit the Bradley--Terry model~\cite{bradley1952rank},
$\Pr(i\succ j)=e^{q_i}/(e^{q_i}+e^{q_j})$, by maximizing the log-likelihood of the observed win fractions.
Here, $q_i$ is the fitted quality score for tokenizer $i$.
Ties count as half a win for each side.
Each SBS comparison set contributes equally to the fit, regardless of its number of judgments.
We standardize the scores as $(q_i-\bar q)/\sigma_q$ to obtain zero mean and unit variance.
\Cref{sec:appendix_robustness} tests alternative weighting and tie handling.

\paragraph{Participation and ethics.}
All annotators were informed that their judgments would be used to study model quality and agreed to participate voluntarily as part of their regular work.
No formal ethics review was conducted: this was treated as a routine internal comparison of generated images without offensive content.

\begin{table*}[t]
\centering
\caption{\textbf{Tokenizers differ in width, depth, and bottleneck attention.}
All models use $f8$ downsampling; $C$ denotes latent channels.
Width multipliers apply to a base width of 128, and block counts run from highest to lowest resolution.
$\checkmark$ indicates attention in both bottlenecks; -- indicates no attention.
Parameter counts include only the encoder and decoder.}
\label{tab:architectures}
\small
\setlength{\tabcolsep}{5pt}
\renewcommand{\arraystretch}{1.08}
\begin{tabular*}{\textwidth}{@{\extracolsep{\fill}}lcccccrr@{}}
\toprule
 & & & \multicolumn{2}{c}{Residual blocks} & & \multicolumn{2}{c}{Parameters (M)} \\
\cmidrule(lr){4-5}\cmidrule(lr){7-8}
VAE & $C$ & Width multipliers & Encoder & Decoder & Attention & Encoder & Decoder \\
\midrule
Model~1 & 32 & 1,\,2,\,4,\,4 & 2,\,2,\,2,\,2 & 3,\,3,\,3,\,3 & $\checkmark$ & 34.8 & 50.8 \\
REPA-E~exp & 32 & 1,\,2,\,4,\,8 & 2,\,2,\,2,\,2 & 3,\,3,\,3,\,3 & -- & 86.5 & 131.9 \\
FLUX.2~\cite{bfl2025flux2} & 32 & 1,\,2,\,4,\,4 & 2,\,2,\,2,\,2 & 3,\,3,\,3,\,3 & $\checkmark$ & 34.4 & 49.6 \\
Model~2 & 32 & 1,\,2,\,4,\,4 & 2,\,2,\,2,\,2 & 3,\,3,\,3,\,3 & $\checkmark$ & 34.8 & 50.8 \\
Model~3 & 32 & 1,\,2,\,4,\,8 & 2,\,2,\,2,\,2 & 3,\,3,\,3,\,3 & -- & 86.5 & 131.9 \\
VF~exp & 32 & 1,\,2,\,4,\,8 & 2,\,2,\,2,\,2 & 3,\,3,\,3,\,3 & -- & 86.5 & 131.9 \\
FLUX.1~\cite{bfl2024flux} & 16 & 1,\,2,\,4,\,4 & 2,\,2,\,2,\,2 & 3,\,3,\,3,\,3 & $\checkmark$ & 34.3 & 49.5 \\
Model~4 & 64 & 1,\,2,\,4,\,8 & 2,\,2,\,2,\,2 & 3,\,3,\,3,\,3 & -- & 87.0 & 133.3 \\
Model~5 & 16 & 1,\,2,\,4,\,8 & 1,\,2,\,2,\,3 & 2,\,3,\,3,\,4 & -- & 104.7 & 149.9 \\
Model~6 & 16 & 1,\,2,\,4,\,8 & 2,\,2,\,2,\,2 & 3,\,3,\,3,\,3 & -- & 86.2 & 131.3 \\
Model~7 & 16 & 1,\,2,\,4,\,8 & 2,\,2,\,2,\,2 & 3,\,3,\,3,\,3 & -- & 86.2 & 131.3 \\
Model~8 & 32 & 1,\,2,\,4,\,8 & 2,\,2,\,2,\,2 & 3,\,3,\,3,\,3 & -- & 86.5 & 131.9 \\
Model~9 & 16 & 1,\,2,\,4,\,8 & 2,\,2,\,2,\,2 & 3,\,3,\,3,\,3 & -- & 86.2 & 131.3 \\
Model~10 & 16 & 1,\,2,\,4,\,8 & 2,\,2,\,2,\,2 & 3,\,3,\,3,\,3 & -- & 86.2 & 131.3 \\
Model~11 & 32 & 1,\,2,\,4,\,8 & 2,\,2,\,2,\,2 & 3,\,3,\,3,\,3 & -- & 86.5 & 131.9 \\
Recon~exp & 32 & 1,\,2,\,4,\,8 & 2,\,2,\,2,\,2 & 3,\,3,\,3,\,3 & -- & 86.5 & 131.9 \\
Model~12 & 16 & 1,\,2,\,4,\,8 & 1,\,2,\,2,\,3 & 3,\,3,\,3,\,3 & -- & 104.7 & 131.3 \\
\bottomrule
\end{tabular*}

\end{table*}

\subsection{Diagnostic Metrics}
\label{sec:supp:latent-statistics}

\paragraph{Spatial statistics.}
We compute CDS, LDS, and RMSC on all 50,000 ImageNet validation images, resizing the shorter side to 256~px and taking a $256\times256$ center crop.
CDS measures spatial correlation decay, as defined in \cref{sec:analysis_setup}.
Following iREPA~\cite{singh2025irepa}, LDS compares local and distant similarity: it subtracts the mean cosine similarity of latent vectors at Manhattan distance at least six grid cells from that of horizontal and vertical neighbors.
RMSC measures the root-mean-square deviation of L2-normalized latent vectors from their spatial mean.
LDS and RMSC are computed per image and averaged over the dataset.

\paragraph{Reconstruction.}
We measure reconstruction quality with PSNR, SSIM, and rFID on the same ImageNet validation set, using bicubic resizing and $256\times256$ center crops.
PSNR is averaged over images, and SSIM uses an 11-pixel Gaussian window.
For rFID, original and reconstructed images are resized to $299\times299$ before extracting 2048-dimensional Inception features.
The reconstruction benchmark for the method comparisons uses a separate protocol, described in \cref{sec:supp:datasets}.

\paragraph{Linear probe.}
The linear probe predicts ImageNet classes from frozen latent features.
We spatially average each latent to a $C$-dimensional vector, standardize the features, and fit logistic regression.
A split of ImageNet validation stratified by class provides 40,000 training and 10,000 evaluation images, processed with a square center crop and Lanczos resizing to $256\times256$.
Regularization is selected from $\{10^{-3},\ldots,10^2\}$ on the same evaluation split used to report accuracy.

\paragraph{Few-mode bias.}
Motivated by SSVAE~\cite{liu2025spectral}, this diagnostic measures how strongly latent variation is concentrated in a few channel modes.
We compute it as $1-r_{\mathrm{eff}}/C$, where $r_{\mathrm{eff}}$ is the effective rank of the channel eigenspectrum and $C$ is the number of latent channels.
We evaluate it for 12 checkpoints on 50,000 randomly sampled DeepFashion~\cite{liu2016deepfashion} training images at 256~px.
Its correlation in \cref{tab:correlations_full} therefore uses this subset and the corresponding original BT fit.

\paragraph{NR-CLIP.}
We follow the definition in \cref{eq:analysis:nr-corruption,eq:analysis:nr-clip}.
Input images undergo a square center crop followed by Lanczos resizing.
We sample one Gaussian perturbation per image--caption pair and noise level.
Method-development comparisons use a separate subset at $512\times512$ (\cref{sec:supp:development}), so absolute scores are compared only within each protocol.

\subsection{Correlations and Robustness}
\label{sec:supp:correlations}
\label{sec:appendix_robustness}

Among the additional diagnostics in \cref{tab:correlations_full}, RMSC correlates with human preference, whereas SSIM and few-mode bias show little association.
The NR-CLIP association is more sensitive to panel composition than the CDS association.

\begin{table}[!htbp]
\centering
\caption{\textbf{Spatial diagnostics are more predictive of human preference than reconstruction metrics.}
The full-panel comparison extends \cref{tab:correlations} with RMSC and SSIM.
Few-mode bias retains its original 12-checkpoint subset and BT fit.
The sign of rFID is reversed so that higher is consistently better.}
\label{tab:correlations_full}
\footnotesize
\setlength{\tabcolsep}{3pt}
\begin{tabular}{lrr}
\toprule
Statistic & Pearson $r$ & $n$ \\
\midrule
CDS & $\mathbf{0.946}$ & 17 \\
LDS & 0.876 & 17 \\
RMSC & 0.806 & 17 \\
Linear probe (ImageNet) & 0.789 & 17 \\
NR-CLIP & 0.827 & 17 \\
Few-mode bias & $-0.110$ & 12 \\
PSNR & 0.035 & 17 \\
SSIM & 0.097 & 17 \\
$-$rFID & 0.288 & 17 \\
\bottomrule
\end{tabular}

\end{table}

\begin{table}[!htbp]
\centering
\caption{\textbf{The CDS--preference association persists under changes to votes, panel composition, and slope fitting.}
Vote and model bootstrap intervals use 2,000 resamplings of judgments within SBS comparison sets and 10,000 resamplings of tokenizers, respectively.
Parentheses give subset sizes.}
\label{tab:robustness}
\footnotesize
\setlength{\tabcolsep}{3pt}
\begin{tabular}{lrr}
\toprule
Variant & Original 13 & Full 17 \\
\midrule
Reference, Pearson $r$ & 0.870 & 0.946 \\
Reference, Spearman $\rho$ & 0.731 & 0.860 \\
\addlinespace[2pt]
\multicolumn{3}{l}{\emph{Human judgments}} \\
BT weighted per judgment & 0.865 & 0.944 \\
BT excluding ties & 0.875 & 0.946 \\
Vote bootstrap, $2.5$--$97.5\%$ & 0.69--0.92 & 0.88--0.96 \\
\addlinespace[2pt]
\multicolumn{3}{l}{\emph{Tokenizer panel}} \\
Model bootstrap, $2.5$--$97.5\%$ & 0.45--0.96 & 0.88--0.98 \\
Leave-one-out, min--max & 0.73--0.90 & 0.94--0.96 \\
Without FLUX.2 & 0.733 (12) & 0.940 (16) \\
Our models only & 0.728 (11) & 0.944 (15) \\
16-channel models only & 0.398 (7) & 0.394 (7) \\
Models with $\geq 5$ SBS sets & 0.940 (7) & 0.940 (7) \\
\addlinespace[2pt]
\multicolumn{3}{l}{\emph{CDS fitting window}} \\
Slope window $\delta=1,\dots,6$ & 0.888 & 0.957 \\
Slope window $\delta=1,\dots,12$ & 0.769 & 0.879 \\
\bottomrule
\end{tabular}

\end{table}

The checks in \cref{tab:robustness} vary the preference fit, tokenizer panel, and CDS fitting window.
Reweighting judgments, excluding ties, or leaving out individual checkpoints has little effect on the full-panel CDS correlation.
The association is weaker within the seven 16-channel models, although controlling for channel count in the original 13-model panel gives partial $r=0.863$.

\begin{figure}[!htbp]
\centering
\includegraphics[width=0.95\linewidth]{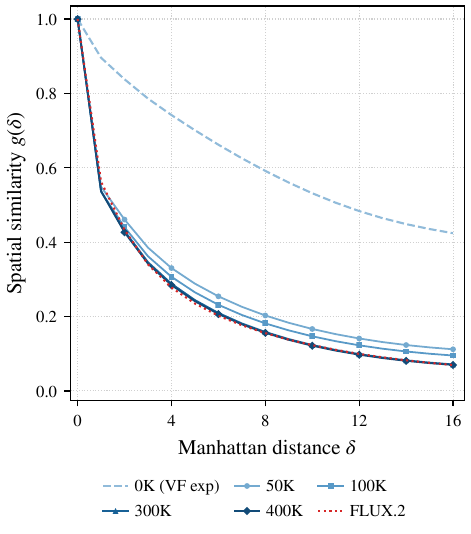}
\caption{\textbf{REPA-E rapidly reduces excess spatial correlation.} The initialization is VF~exp (0K, dashed); darker blue denotes later joint VAE--DiT training. FLUX.2 is the red dotted reference.}
\label{fig:evolution}
\end{figure}

\begin{figure}[t]
\centering
\includegraphics[width=0.95\linewidth]{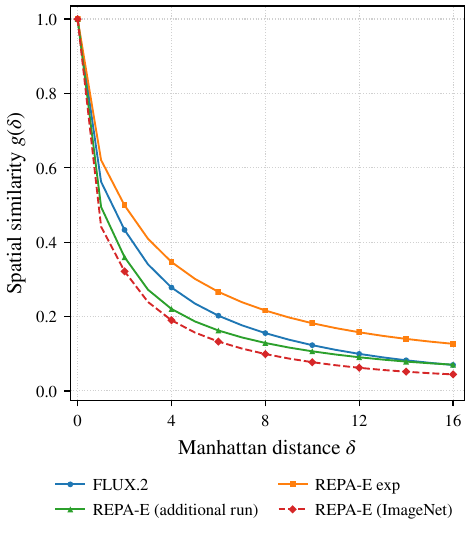}
\caption{\textbf{Similar correlograms emerge across REPA-E runs.} The panel's REPA-E~exp is compared with two additional runs, including one trained on ImageNet. FLUX.2 provides a common reference.}
\label{fig:flux2_vs_repae}
\end{figure}

\subsection{Correlograms Across Models and Training}
\label{sec:appendix_correlograms}

For all tokenizers, correlograms are computed on ImageNet validation images at $256\times256$ using the definition in \cref{eq:correlogram}.

\paragraph{Evolution during joint training.}
REPA-E rapidly transforms the slowly decaying VF~exp correlogram into a profile with sharp local decay and low long-range correlation (\cref{fig:evolution}).
Most of this change occurs within the first 50K steps; later training mainly lowers the long-range plateau toward the FLUX.2 reference.

\paragraph{Consistency across runs.}
Different REPA-E runs share a similar correlogram shape, with rapid local decay and a low long-range plateau close to the FLUX.2 profile (\cref{fig:flux2_vs_repae}).
This recurring structure suggests that the REPA-E training recipe consistently shapes latent spatial correlations.

\begin{figure}[!htbp]
\centering
\includegraphics[width=0.95\linewidth]{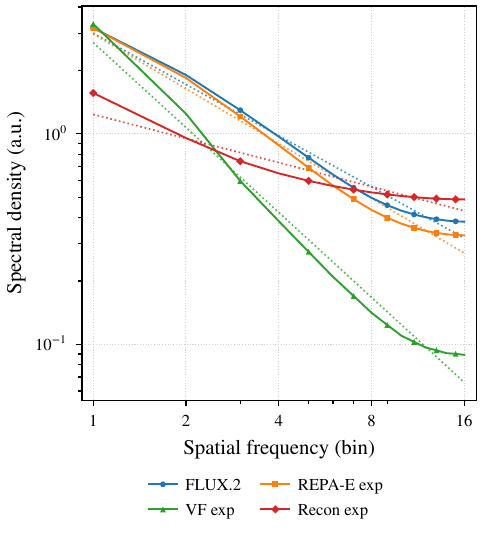}
\caption{\textbf{Correlogram transforms recover the qualitative ordering of spectral slopes.} The slopes for FLUX.2 and REPA-E~exp fall between those for VF~exp and Recon~exp, consistent with \cref{fig:psd}. Dotted lines show power-law fits over bins 1--16.}
\label{fig:psd_wk}
\end{figure}

\subsection{Spectra and Correlogram Transforms}
\label{sec:appendix_spectra}

\paragraph{Direct spectral measurement.}
We estimate latent power spectra~\cite{skorokhodov2025diffusability,ning2026spectrum} on 1,000 images from the internal evaluation dataset at 256~px (\cref{fig:psd}).
Each channel map is mean-centered and transformed with a 2D orthonormal DCT-II.
Squared coefficients are averaged over channels and images, grouped into 16 radial bins excluding DC, and normalized by latent variance.
Power-law fits use bins 1--16; restricting the fit to bins 1--11 preserves the ordering of slopes.

\paragraph{From correlograms to spectra.}
To connect these spectra with the spatial profiles in \cref{sec:appendix_correlograms}, we apply a Blackman--Tukey transform motivated by the Wiener--Khinchin relation~\cite{wiener1930generalized,khintchine1934korrelationstheorie}.
We estimate the plateau by $g(16)$ and subtract it, giving $\tilde g(\delta)=g(\delta)-g(16)$.
With a Bartlett lag window $w(\delta)=1-\delta/17$, the transform is
\begin{equation}
S(f)=\tilde g(0)+2\sum_{\delta=1}^{16}w(\delta)\,\tilde g(\delta)\cos(2\pi f\delta)
\label{eq:supp:correlogram-spectrum}
\end{equation}
at $f=b/32$ cycles per latent cell, for $b=1,\ldots,16$.
The correlogram uses L2-normalized latent vectors, Manhattan-distance averaging, and lags up to 16; its transform is therefore a qualitative diagnostic rather than an exact reconstruction of the raw-latent PSD.
Both the direct spectra and the correlogram transforms show the steepest decay for VF~exp and the flattest for Recon~exp, with FLUX.2 and REPA-E~exp close to one another in between (\cref{fig:psd,fig:psd_wk}).

\section{TAN-VAE: Training and Supporting Analysis}
\label{sec:supp:method}

This section expands the method in \cref{sec:method} with training details, the semantic-only comparison, CDS/NR-CLIP diagnostics, and the motivation and reconstruction results for target-aware noising.

\begin{table*}[t]
\centering
\caption{\textbf{Noise distributions and branch settings of the training variants.} The noise family applies to both active branches, with their shifts listed separately. Uniform uses $t\sim\mathcal U(0,1)$; logit-normal uses $\operatorname{logit}(t)\sim\mathcal N(\log s,1)$. All variants share the VAE configuration in \cref{sec:supp:implementation}. A dash denotes an absent detail branch.}
\label{tab:supp:allocation_configuration}
\small
\setlength{\tabcolsep}{4pt}
\begin{tabular}{@{}llcclcc@{}}
\toprule
Variant & Noise distribution & $s_{\rm sem}$ & $s_{\rm det}$ & Detail target & $\beta_{\rm sem}$ & $\beta_{\rm det}$ \\
\midrule
Semantic-only & Uniform & 1 & --- & --- & 1.5 & --- \\
Dual-target & Uniform & 1 & 1 & Image (L1 + LPIPS) & 1.5 & 0.5 \\
\midrule
Semantic-only & Logit-normal & 3 & --- & --- & 1.5 & --- \\
Dual-target & Logit-normal & 1 & 1 & Image (L1 + LPIPS) & 1.5 & 0.5 \\
Dual-target & Logit-normal & 3 & 3 & Image (L1 + LPIPS) & 1.5 & 0.5 \\
\midrule
TAN-VAE (MAE detail branch) & Logit-normal & 3 & $1/3$ & Frozen MAE features & 1.5 & 1.5 \\
TAN-VAE (decoder detail branch) & Logit-normal & 3 & $1/3$ & Image (L1 + LPIPS) & 1.5 & 0.5 \\
\bottomrule
\end{tabular}
\end{table*}

\subsection{Tokenizer Architecture and Training}
\label{sec:supp:implementation}

\paragraph{Shared VAE configuration.}
The tokenizer uses $f8$ downsampling, 32 latent channels, and four resolution stages with widths $(128,256,512,512)$.
Each encoder stage contains two residual blocks; each decoder stage contains three.
The encoder and decoder bottlenecks each contain one spatial self-attention block between two residual blocks.
The decoder uses latent-conditioned spatial normalization.
We train the VAE from scratch on $256\times256$ images using bf16 on 16 NVIDIA H100 GPUs with an effective batch size of 256.
AdamW uses a constant learning rate of $10^{-4}$, betas $(0.9,0.999)$, zero weight decay, and gradient-norm clipping at 1.
One optimizer jointly updates the VAE and both auxiliary predictors; a separate optimizer updates the discriminator with the same AdamW settings.

\paragraph{Clean objective and normalization.}
The clean objective weights mean-reduced L1 and LPIPS by 1 each, KL by $10^{-6}$, and the generator adversarial term by $0.1$.
KL is summed over latent dimensions and averaged over the batch.
The three-layer patch discriminator uses hinge loss from the first update.
The auxiliary branches share non-affine channelwise batch normalization synchronized across devices.
The clean decoder receives the unnormalized posterior sample.

\paragraph{Auxiliary predictors.}
The frozen DINOv2-B teacher reads the image crop resized to $224\times224$ and supplies a $16\times16$ feature grid.
The semantic predictor uses $2\times2$ latent patches and eight time-conditioned Transformer blocks of width 1152, with 16 attention heads and an MLP expansion ratio of four.
The blocks use fixed two-dimensional sinusoidal position embeddings, adaLN-Zero, and GELU activations.
The projector is a three-layer MLP with dimensions $1152\to2048\to2048\to768$ and SiLU between layers.
The detail predictor is initialized as a copy of the clean decoder and trained with independent parameters.
It receives the corrupted normalized latent directly, without additional Transformer blocks or timestep conditioning, and minimizes
\begin{equation}
    \mathcal L_{\rm det}=\lVert P_{\rm det}(\bar z_{t_{\rm det}})-x\rVert_1
    +\operatorname{LPIPS}\!\left(P_{\rm det}(\bar z_{t_{\rm det}}),x\right).
\end{equation}
Only the clean VAE objective updates the clean decoder.

\paragraph{MAE detail branch.}
TAN-VAE (MAE detail branch) replaces image reconstruction with prediction of frozen MAE-L~\cite{he2022mae} features using the alignment loss in \cref{eq:method:feature}, while retaining the $(3,1/3)$ noise allocation.
The targets are unmasked final encoder patch features from the image crop resized to $512\times512$, forming a $32\times32$ grid.
A second eight-block, time-conditioned predictor uses the same width, attention heads, and MLP ratio as the semantic predictor, with latent patches of size one and a projector output dimension of 1024.

\begin{figure*}[t]
    \centering
    \includegraphics[width=\textwidth]{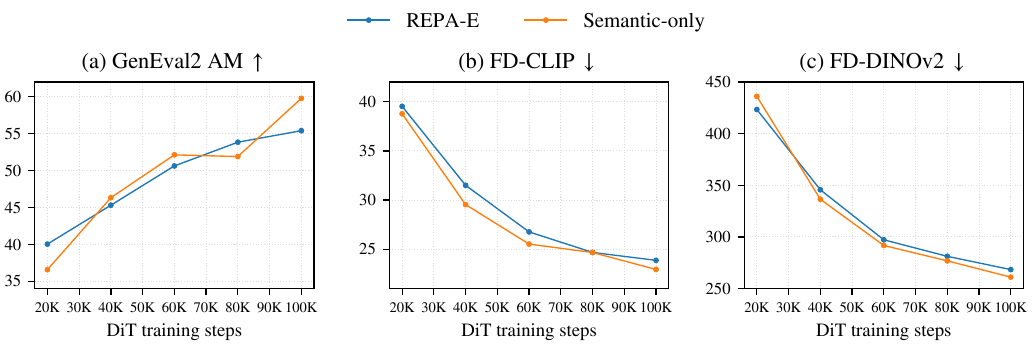}
    \caption{\textbf{Noisy semantic supervision is sufficient to improve downstream generation over REPA-E.}
    With the same DiT training budget, semantic-only achieves better final (a) prompt following (GenEval2) and (b, c) visual quality (FD-CLIP and FD-DINOv2).
    These results motivate learning noise-robust semantics without the full generative training branch.}
    \label{fig:method:semantic-dynamics}
\end{figure*}

\paragraph{Mapping the training variants.}
All variants in \cref{tab:supp:allocation_configuration} share the VAE backbone, initialization, clean losses, and optimization, and are evaluated at 400K training steps.
The table specifies their auxiliary targets, noise distributions, and loss weights; downstream ablations are reported in \cref{tab:benchmarking:controls}.
Dual-target (uniform) corresponds to the RoAR-VAE recipe~\cite{yue2026roar}, with uniform-noise supervision for both semantic prediction and auxiliary reconstruction.
The ImageNet training comparison is reported in \cref{sec:supp:imagenet}.

\subsection{Semantic-Only Training and REPA-E}
\label{sec:supp:semantic-only}

\paragraph{Removing the generative training branch.}
The semantic-only variant isolates the noisy feature-alignment path of REPA-E~\cite{leng2025repae}.
Its predictor retains the architecture of the first eight time-conditioned DiT blocks and the feature projector, while omitting the remaining blocks, the denoising output head, and the diffusion loss.
For each image, we sample the VAE posterior, normalize the latent, and corrupt it with Gaussian noise at a uniformly sampled level $t\sim\mathcal U(0,1)$.
The predictor maps this noisy latent to frozen DINOv2-B features of the clean image using the cosine alignment loss in \cref{eq:method:feature}.
The alignment gradient updates both the predictor and the VAE encoder, with coefficient $\beta_{\rm sem}=1.5$.

\paragraph{Preserving the clean VAE objective.}
The clean decoder continues to reconstruct the uncorrupted posterior sample, with the same reconstruction, perceptual, KL, and adversarial losses described in \cref{sec:supp:implementation}.
There is no auxiliary detail branch: semantic-only refers to the additional supervision on noisy latents, while clean-image reconstruction remains part of training.
After tokenizer training, the semantic predictor is discarded, and a separate downstream DiT is trained with the VAE frozen.

\paragraph{Downstream learning curves.}
\Cref{fig:method:semantic-dynamics} provides the learning curves underlying the endpoint comparison in \cref{tab:method:semantic-comparison}.
This uniform-noise variant is distinct from the logit-normal semantic-only control with $s=3$ in the allocation ablations.
Both tokenizers use the same training budget and remain frozen during the downstream DiT training shown in these curves.

\subsection{CDS and NR-CLIP During Method Development}
\label{sec:supp:development}

\Cref{fig:method:cds-nr} uses the metric definitions in \cref{sec:analysis_setup}, evaluated on shared subsets of 2,000 images for CDS and 979 image--caption pairs at $512\times512$ for NR-CLIP.
Our variants are evaluated at 400K steps; the four public references are selected for strong joint CDS and NR-CLIP values.
This is a comparison of training variants during method development, not a correlation study.

The trade-off among strong checkpoints guides our choice of training targets and corruption distributions.
We seek a balance between latent spatial structure and semantic noise robustness, using both proxies to assess these choices before downstream training.

\begin{table*}[t]
\centering
\caption{\textbf{TAN-VAE leads on all reconstruction metrics in the fixed-semantic-shift comparison.}
All variants use semantic shift $3$, 400K training steps, and identical evaluation settings. Shifts are $(s_{\rm sem},s_{\rm det})$; a dash denotes no detail branch. Bold, underlining, and italics denote first, second, and third place.}
\label{tab:supp:allocation-reconstruction}
\small
\setlength{\tabcolsep}{5pt}
\begin{tabular}{llcccccc}
\toprule
& & \multicolumn{3}{c}{Internal evaluation dataset} & \multicolumn{3}{c}{ImageNet subset} \\
\cmidrule(lr){3-5}\cmidrule(lr){6-8}
Variant & Shifts & PSNR $\uparrow$ & LPIPS $\downarrow$ & rFID $\downarrow$ & PSNR $\uparrow$ & LPIPS $\downarrow$ & rFID $\downarrow$ \\
\midrule
Semantic-only & $(3,\text{\textemdash})$ & \textit{35.07} & \textit{0.0319} & \textit{0.618} & \textit{33.35} & \textit{0.0361} & \textit{0.754} \\
Dual-target & $(3,3)$ & \underline{35.79} & \underline{0.0286} & \underline{0.585} & \underline{33.53} & \underline{0.0345} & \underline{0.681} \\
TAN-VAE & $(3,1/3)$ & \textbf{35.87} & \textbf{0.0259} & \textbf{0.485} & \textbf{33.61} & \textbf{0.0320} & \textbf{0.626} \\
\bottomrule
\end{tabular}
\end{table*}

\begin{table*}[t]
\centering
\caption{\textbf{Low-power latent components matter for reconstruction, especially under mild corruption.}
Removing the lowest-power half of components increases clean-decoder LPIPS.
For the detail predictor, $\Delta$LPIPS measures the reconstruction cost of removal at each noise level.}
\label{tab:supp:mode-intervention}
\small
\setlength{\tabcolsep}{5pt}
\begin{tabular}{@{}lrrrrr@{}}
\toprule
& Removed & \multicolumn{2}{c}{Clean-decoder LPIPS $\downarrow$} & \multicolumn{2}{c}{Detail-predictor $\Delta$LPIPS} \\
\cmidrule(lr){3-4}\cmidrule(lr){5-6}
Tokenizer & energy (\%) & Full latent & Components removed & Mild noise ($t=0.25$) & Strong noise ($t=0.75$) \\
\midrule
Semantic-only (uniform) & 9.99 & 0.0064 & 0.0896 & --- & --- \\
Dual-target (uniform) & 9.77 & 0.0055 & 0.0676 & 0.0402 & 0.0056 \\
TAN-VAE & 9.63 & 0.0054 & 0.0754 & 0.0531 & 0.0063 \\
\bottomrule
\end{tabular}
\end{table*}

\subsection{Understanding Target-Aware Noising}
\label{sec:supp:accessibility}

We motivate target-aware noising through a simple model of recovery under noise and evaluate its reconstruction benefit through a controlled training ablation.

\subsubsection*{Mode power and noise robustness}
Latent modes are orthonormal eigenvectors of the covariance of the normalized latent across images.
Each mode describes a pattern of variation across channels and spatial positions; its eigenvalue $\nu_i$ is the variance, or power, of that pattern.
For the corruption $\bar z_t=(1-t)\bar z+t\epsilon$, dividing by $1-t$ gives additive Gaussian noise with variance $\sigma^2=(t/(1-t))^2$.
In a linear recovery model, the fraction of a mode's variance recoverable from its noisy observation is
\begin{equation}
    q_i=\frac{\nu_i}{\nu_i+\sigma^2}.
    \label{eq:supp:mode_accessibility}
\end{equation}
Thus, high-power modes remain readable at stronger corruption, whereas low-power modes require cleaner inputs.

\subsubsection*{Power and image importance}
A mode's power does not determine how useful it is for a particular target.
A low-power component can encode image structure that matters for reconstruction, even though it contributes little to total latent variance.
Likewise, representations with similar power spectra may carry different semantic information in their noise-resistant components.
When power decreases with spatial frequency, lower-frequency components have higher signal-to-noise ratios, consistent with spectral accounts of diffusion~\cite{dieleman2024spectral,skorokhodov2025diffusability,ning2026spectrum}.
Their usefulness for semantics also depends on the information they carry.

\subsubsection*{Motivating target-dependent noise}
Strong-noise semantic alignment encourages semantic information to remain accessible through noise-resistant components.
Requiring detailed reconstruction under equally strong corruption may place competing demands on those components.
We hypothesize that assigning milder corruption to the detail branch reduces this competition: lower-power components can support image-specific information without every detail having to survive strong noise.
The expected benefit is a better balance between semantic robustness and reconstruction fidelity.
The linear recovery model provides intuition for this hypothesis. We assess the resulting reconstruction--robustness balance below and downstream generation quality in \cref{sec:supp:allocation-results}.

\subsubsection*{Reconstruction under controlled noise allocation}
The comparison between Dual-target $(3,3)$ and TAN-VAE $(3,1/3)$ changes only the detail-branch noise distribution, with the semantic branch, architecture, and training budget fixed.
TAN-VAE achieves the best PSNR, LPIPS, and rFID among these fixed-semantic-shift variants on both datasets (\cref{tab:supp:allocation-reconstruction}), while retaining comparable NR-CLIP to Dual-target $(3,3)$ (\cref{tab:method:nr-reconstruction}).

\subsubsection*{Intervening on low-power latent components}
We test whether low-power latent components carry information needed for reconstruction.
For each tokenizer, we estimate channel-covariance components at each spatial Fourier frequency on 256 calibration images and remove the lowest-power half by zeroing their centered coefficients.
We compare reconstructions before and after removal using LPIPS on 64 separate images at $256\times256$.
We also test the detail predictor under mild and strong corruption, using the same noise draw for the intact and modified latent.

\Cref{tab:supp:mode-intervention} shows that removing only about 10\% of centered latent energy substantially worsens reconstruction.
Thus, low power does not imply low importance for image fidelity.
For both dual-target variants, the reconstruction cost of removing these components is larger under mild corruption.
These components therefore contribute more to detail prediction at lower noise, supporting the motivation for our allocation; its downstream benefit is tested in \cref{sec:benchmarking:ablation}.

\section{Experiments: Protocols and Extended Results}
\label{sec:supp:experiments}

The comparisons below supplement \cref{sec:experiments}. Dataset definitions and evaluation settings precede public-baseline results, allocation controls, and extensions to other data and generator scales.

\subsection{Datasets and Evaluation Subsets}
\label{sec:supp:datasets}

\paragraph{Internal training dataset.}
Our main tokenizer training experiments use a 100-million-image subset of an internal research dataset.
The source collection combines general-domain images from open datasets and online image repositories.
It covers people, animals, natural scenes, buildings, interiors, and everyday objects, with styles ranging from studio and mobile photography to artwork, sketches, anime, and 3D renderings.
The compared training variants use this common subset at $256\times256$ resolution, following the setup in \cref{sec:supp:implementation}.

\paragraph{Internal evaluation dataset.}
The internal evaluation dataset is curated to cover diverse text-to-image generation scenarios.
Its images are excluded from the 100-million-image tokenizer training subset.
It contains paired images and captions, with images selected across content subcategories to provide representative coverage.
For generation evaluation, captions serve as prompts and the corresponding image subsets provide the reference feature statistics for FD-CLIP and FD-DINOv2.
Reconstruction is evaluated on a 2,000-image subset of the internal evaluation dataset and a subset of 1,711 images sampled from ImageNet, with the evaluation settings given below.

\paragraph{Reconstruction evaluation.}
The internal image set contains 2,000 images at varying stored resolutions; no resizing is applied during reconstruction evaluation.
A center crop rounds each spatial dimension down to a multiple of 32, giving widths of 224--1,696 pixels and heights of 384--1,920 pixels.
The ImageNet subset contains 1,711 stored $512\times512$ images, used without further spatial preprocessing.
Evaluation uses bf16 model inference and VGG-based LPIPS; rFID is computed over all real and reconstructed images in each set using Inception-v3 features.
All tokenizers use the same evaluation protocol.

\subsection{Generation and Metric Protocols}
\label{sec:supp:evaluation}

The main tokenizer comparison fixes the downstream DiT training budget at 100K steps.
The REPA-E and semantic-only comparison also uses a common tokenizer training budget.

\paragraph{Benchmark scope and released tokenizers.}
The main comparison uses the original DiffusionBench training recipe with frozen VAE tokenizers and a common 100K-step generator budget.
The E2E tokenizers are the public REPA-E releases~\cite{leng2025repae}: E2E-FLUX.1, E2E-SD3.5, E2E-Qwen-Image, and E2E-VAVAE.\footnote{\href{https://github.com/End2End-Diffusion/REPA-E\#-model-releases-hugging-face-compatible-vaes}{Official REPA-E checkpoint releases}.}
Results with 200K DiT steps and full-scale T2I systems trained under different conditions are excluded from the main comparison.
RAE-based comparisons are retained in \cref{tab:supp:full_reference}.
REG~\cite{wu2025reg} is excluded because it modifies DiT training by jointly denoising image latents and a semantic token.

\paragraph{Motivation for the evaluation criteria.}
On ImageNet, better generation FID can accompany weaker reconstruction~\cite{xu2026ifid}.
Inception-based FID can disagree with human judgments~\cite{jayasumana2024rethinking}; optimizing distances in modern feature spaces can improve visual quality while worsening Inception FID~\cite{yang2026fdloss}.
GenEval2 broadens concept coverage and compositional complexity, while Soft-TIFA evaluates individual visual concepts and relations~\cite{kamath2025geneval2}.
AM is our main prompt-following score, with GM retained as a complementary summary.

\paragraph{Aggregate benchmark scores.}
For an overall comparison, we average the three benchmark scores with equal weights:
\begin{equation}
    \begin{aligned}
        M_{\rm GE}&=100\,(G_1+D+A)/3,\\
        M_{\rm GE2}&=(G_{2,\mathrm{AM}}+100D+100A)/3,
    \end{aligned}
    \label{eq:benchmarking:aggregate}
\end{equation}
where $G_1$, $D$, and $A$ denote GenEval, DPG-Bench, and GenAI-Bench scores on $[0,1]$, and $G_{2,\mathrm{AM}}$ denotes GenEval2 AM on $[0,100]$.
Both means are on a 0--100 scale and summarize the component scores reported alongside them.
Each mean combines evaluations of the same DiT checkpoint.

\begin{table}[!htbp]
    \centering
    \caption{\textbf{TAN-VAE outperforms the compared RAE baselines on aggregate prompt following.}
    All generators are evaluated after 100K DiT training steps.
    Published values are from DiffusionBench Table~3~\cite{leng2026diffusionbench}; measured values are for TAN-VAE.
    Public full-scale T2I systems, 200K runs, pixel-space generators, and MeanFlow are outside this tokenizer comparison.
    REG variants are excluded because they modify DiT training~\cite{wu2025reg}. \textbf{Bold}, \underline{underlining}, and \textit{italics} indicate the best, second-best, and third-best values in each column, respectively.}
    \footnotesize
    \setlength{\tabcolsep}{3pt}
    \begin{tabular}{@{}lcccc@{}}
        \toprule
        Tokenizer & GenEval $\uparrow$ & DPG $\uparrow$ & GenAI $\uparrow$ & $\mathrm{Mean}_{\mathrm{GE}}\uparrow$ \\
        \midrule
DINOv2-B & 0.6280 & 0.8100 & 0.7070 & 71.500 \\
DINOv3-B & 0.6360 & 0.8280 & 0.7180 & 72.733 \\
SigLIP2-B & 0.6060 & 0.8090 & 0.7180 & 71.100 \\
PE-L & 0.5860 & 0.8180 & \underline{0.7230} & 70.900 \\
SpatialPE-L & 0.5350 & 0.7900 & 0.6940 & 67.300 \\
LangPE-L & 0.6330 & 0.8260 & \textbf{0.7240} & 72.767 \\
SD-VAE-EMA & 0.5780 & 0.8040 & 0.6910 & 69.100 \\
SD-VAE-MSE & 0.6240 & 0.8130 & 0.7010 & 71.267 \\
SDXL-VAE & 0.6170 & 0.8120 & 0.7050 & 71.133 \\
SD3.5-VAE & 0.6400 & 0.8180 & 0.7020 & 72.000 \\
Qwen-Image-VAE & 0.6110 & 0.8020 & 0.7040 & 70.567 \\
E2E-FLUX.1-VAE & 0.6250 & 0.8230 & 0.7060 & 71.800 \\
E2E-SD3.5-VAE & 0.6370 & \textbf{0.8400} & 0.7150 & 73.067 \\
E2E-Qwen-Image-VAE & \textbf{0.6910} & \textit{0.8350} & 0.7140 & \textbf{74.667} \\
FLUX.1-VAE & 0.5590 & 0.7960 & 0.6840 & 67.967 \\
FLUX.2-VAE~\cite{bfl2025flux2} & \textit{0.6750} & 0.8300 & 0.7120 & \textit{73.900} \\
E2E-VAVAE & 0.6320 & 0.8240 & 0.7030 & 71.967 \\
\textbf{TAN-VAE (ours)} & \underline{0.6754} & \underline{0.8387} & \textit{0.7229} & \underline{74.568} \\
\bottomrule
    \end{tabular}
    \label{tab:supp:full_reference}
\end{table}

\begin{table*}[t]
\centering
\caption{\textbf{TAN-VAE improves prompt following and visual quality over uniform-noise dual-target training.}
Both generators use the DiffusionBench recipe and EMA weights at 100K DiT training steps. All scores are measured by us. Bold and underlining mark the better and second-best values, respectively.}
\label{tab:supp:uniform-comparison}
\small
\setlength{\tabcolsep}{4pt}
\begin{tabular}{@{}l*{9}{c}@{}}
\toprule
& \multicolumn{4}{c}{Original DiffusionBench} & \multicolumn{3}{c}{GenEval2-based evaluation} & \multicolumn{2}{c}{Visual quality} \\
\cmidrule(lr){2-5}\cmidrule(lr){6-8}\cmidrule(lr){9-10}
Tokenizer & GenEval $\uparrow$ & DPG $\uparrow$ & GenAI $\uparrow$ & $M_{\rm GE}\uparrow$ & AM $\uparrow$ & GM $\uparrow$ & $M_{\rm GE2}\uparrow$ & $\mathrm{FD}_{\mathrm{CLIP}}\downarrow$ & $\mathrm{FD}_{\mathrm{DINOv2}}\downarrow$ \\
\midrule
Dual-target (uniform) & \underline{0.6709} & \underline{0.8265} & \underline{0.7120} & \underline{73.647} & \underline{58.88} & \underline{15.83} & \underline{70.91} & \underline{21.359} & \underline{264.430} \\
TAN-VAE & \textbf{0.6754} & \textbf{0.8387} & \textbf{0.7229} & \textbf{74.568} & \textbf{62.35} & \textbf{17.86} & \textbf{72.84} & \textbf{21.216} & \textbf{256.949} \\
\bottomrule
\end{tabular}
\end{table*}

\paragraph{GenEval2.}
The current measurements use 800 official prompts, one image per prompt, $256\times256$ generation, CFG 6, 50 sampling steps, and bf16 inference.
The generation seed is 42 plus the official prompt index.
AM and GM are reported on a 0--100 scale.
The NanoGen comparisons use the official GenEval2 implementation with unmodified Soft-TIFA scoring and Qwen3-VL-8B-Instruct as the evaluator.
DPG and GenAIBench are combined with AM only for rows with compatible measurements from the same downstream checkpoint.
For the 11 released DiffusionBench checkpoints, the GenEval2-based mean combines newly measured AM with reported DPG/GenAIBench for the same published checkpoints.

\paragraph{Feature distances on the internal evaluation dataset.}
We compute both feature distances against fixed reference statistics from the paired image--caption subsets in \cref{sec:supp:datasets}.
FD-CLIP uses 3,000 generated and 3,000 reference images, with 768-dimensional projected features from CLIP ViT-L/14.
FD-DINOv2 uses 2,997 generated and 5,000 reference images, with 1024-dimensional final CLS features from DINOv2-L.
Features are not L2-normalized; we use each encoder's pretrained image preprocessing and the same Fr\'echet implementation across tokenizers.
Each metric has its own fixed prompt set, shared across tokenizers.
Generation uses DiffusionBench EMA 100K models at $256\times256$, CFG 6, and 50 sampling steps, with matched prompt-index seeds.

\paragraph{NanoGen training configuration.}
Our DiffusionBench runs use its NanoGen recipe~\cite{leng2026diffusionbench}: a 28-block transformer of width 1152 followed by a two-block head of width 2048, with $2\times2$ latent patches and Qwen3-0.6B text conditioning.
Training uses the BLIP3o mixture of JourneyDB, long-caption, and short-caption subsets at $256\times256$, with a global batch size of 1024 and 10\% conditioning dropout.
The velocity-prediction objective uses logit-normal noise and the benchmark's dimension-dependent timestep shift.
AdamW uses learning rate $2\times10^{-4}$, betas $(0.9,0.95)$, zero weight decay, and gradient clipping at 1; EMA decay is 0.9995.
All generation comparisons use EMA weights after 100K DiT training steps, with frozen tokenizers and fixed evaluation prompts.

\subsection{Public Tokenizer Comparisons and Learning Curves}
\label{sec:supp:public-comparison}

Beyond the VAE baselines in \cref{sec:benchmarking:current}, we compare with representation autoencoders (RAEs) evaluated in DiffusionBench.
TAN-VAE achieves a higher aggregate prompt-following score than all RAE baselines in this comparison (\cref{tab:supp:full_reference}).

\paragraph{FLUX.2-VAE learning-curve baseline.}
We reran DiffusionBench with the fixed FLUX.2-VAE tokenizer to obtain intermediate DiT checkpoints for \cref{fig:teaser}; \cref{tab:benchmarking:main} uses the released generator checkpoint.
At the final evaluation step, our rerun achieves higher GenEval2 AM/GM and lower FD-CLIP and FD-DINOv2 than the released checkpoint under the same protocols.
The learning curves therefore compare against a stronger FLUX.2 baseline on these metrics.

\subsection{Noise-Allocation Ablations}
\label{sec:supp:allocation-results}

The downstream controls and their interpretation are presented in \cref{sec:benchmarking:ablation}.
Here, \cref{tab:supp:allocation-reconstruction} extends the reconstruction comparison to both evaluation datasets: at fixed semantic shift, TAN-VAE leads on all six measurements.
Together, these comparisons show that milder detail corruption improves reconstruction and downstream generation.

The MAE detail variant retains the same noise allocation but underperforms the decoder-based variant on all three downstream metrics (\cref{tab:benchmarking:controls}).
Its predictor and loss are specified in \cref{sec:supp:implementation}.

\subsection{Uniform-Noise Dual-Target Comparison}
\label{sec:supp:uniform-comparison}

The Dual-target (uniform) ablation implements the RoAR-VAE training recipe~\cite{yue2026roar} within our tokenizer setup.
TAN-VAE outperforms this variant on every reported prompt-following metric and both feature distances (\cref{tab:supp:uniform-comparison}).
Both tokenizers use the same training budget and downstream evaluation protocol.
This comparison complements the logit-normal allocation controls in \cref{sec:benchmarking:ablation}.

\subsection{Training Data: ImageNet versus a Broader Image Collection}
\label{sec:supp:imagenet}

To examine the role of training data, we train TAN-VAE from scratch on ImageNet using the same architecture, losses, $(3,1/3)$ noise allocation, and 400K-step optimization budget as the main model.
Each tokenizer is then frozen and evaluated through the same 100K-step NanoGen training recipe.
Training on the broader internal dataset improves both prompt following and visual quality (\cref{tab:supp:imagenet-training}).
ImageNet-only training does not recover the full benefit of the recipe in this comparison, supporting the use of broader training data for T2I tokenizers.

\begin{table}[!htbp]
\centering
\caption{\textbf{Broader tokenizer training data improves downstream generation.} Both TAN-VAE variants use the same training budget and noise allocation; only the tokenizer training dataset changes. GenEval2 AM and GM are on a 0--100 scale.}
\label{tab:supp:imagenet-training}
\footnotesize
\setlength{\tabcolsep}{3pt}
\begin{tabular}{@{}lrrrr@{}}
\toprule
Training data & AM $\uparrow$ & GM $\uparrow$ & FD-CLIP $\downarrow$ & FD-DINOv2 $\downarrow$ \\
\midrule
ImageNet & 58.70 & 15.94 & 23.067 & 276.017 \\
Internal & \textbf{62.35} & \textbf{17.86} & \textbf{21.216} & \textbf{256.949} \\
\bottomrule
\end{tabular}
\end{table}

\begin{table}[!htbp]
\centering
\caption{\textbf{TAN-VAE leads on prompt following and FD-CLIP with a 2B generator.} All models are evaluated at 250K DiT training steps using EMA weights. GenEval2 AM and GM are on a 0--100 scale. Bold, underlining, and italics denote first, second, and third place.}
\label{tab:supp:large-scale}
\footnotesize
    \setlength{\tabcolsep}{3pt}
\begin{tabular}{@{}lrrrr@{}}
\toprule
Tokenizer & AM $\uparrow$ & GM $\uparrow$ & FD-CLIP $\downarrow$ & FD-DINOv2 $\downarrow$ \\
\midrule
REPA-E & 65.93 & 37.41 & \textit{15.779} & 244.198 \\
FLUX.2-VAE & \textit{65.96} & \textit{37.69} & \underline{14.639} & \textbf{229.258} \\
E2E-Qwen-Image-VAE & \underline{66.60} & \underline{39.61} & 16.074 & \underline{231.943} \\
TAN-VAE & \textbf{68.52} & \textbf{41.08} & \textbf{13.452} & \textit{236.785} \\
\bottomrule
\end{tabular}
\end{table}

\begin{table*}[t]
\centering
\caption{\textbf{TAN-VAE leads in text fidelity and perceptual reconstruction on OmniDoc-TokenBench.} All scores are measured on the same 2,949 document images. NED follows the benchmark's higher-is-better convention. The line separates public tokenizers from our training variants. Bold, underlining, and italics mark the three best values per column across all rows.}
\label{tab:supp:omnidoc}
\small
\begin{tabular}{@{}lrrrrr@{}}
\toprule
Tokenizer & PSNR $\uparrow$ & SSIM $\uparrow$ & LPIPS $\downarrow$ & rFID $\downarrow$ & NED $\uparrow$ \\
\midrule
SD-VAE-EMA & 16.84 & 0.6478 & 0.1070 & 5.1430 & 0.1813 \\
SD-VAE-MSE & 18.38 & 0.6804 & 0.1048 & 6.1679 & 0.2406 \\
SDXL-VAE & 18.54 & 0.7127 & 0.0955 & 3.6703 & 0.3161 \\
SD3.5-VAE & 23.29 & 0.8950 & 0.0461 & 2.1247 & 0.8489 \\
Qwen-Image-VAE & 24.93 & 0.8996 & 0.0521 & 4.6005 & 0.8629 \\
FLUX.1-VAE & 26.24 & 0.9365 & 0.0248 & \textbf{0.5656} & 0.9230 \\
FLUX.2-VAE & \underline{27.73} & \textbf{0.9544} & \underline{0.0217} & \textit{0.7442} & 0.9283 \\
E2E-FLUX.1-VAE & 24.01 & 0.9121 & 0.0370 & 1.0613 & 0.8884 \\
E2E-SD3.5-VAE & 22.30 & 0.8800 & 0.0495 & 2.2644 & 0.8254 \\
E2E-Qwen-Image-VAE & 22.17 & 0.8774 & 0.0450 & 1.5410 & 0.8401 \\
E2E-VAVAE & 17.62 & 0.6993 & 0.0998 & 3.4471 & 0.3045 \\
\midrule
\multicolumn{6}{@{}l}{\textbf{Our models}} \\
\addlinespace[2pt]
TAN-VAE & \textit{27.65} & \textit{0.9534} & \textbf{0.0211} & \underline{0.7338} & \textbf{0.9341} \\
Semantic-only (logit-normal, $s=3$) & 27.19 & 0.9508 & 0.0241 & 0.9245 & \textit{0.9302} \\
Dual-target (logit-normal, $s=1$) & 27.32 & 0.9521 & 0.0227 & 0.8508 & 0.9287 \\
Dual-target (logit-normal, $s=3$) & 27.38 & 0.9509 & 0.0234 & 0.7729 & \underline{0.9320} \\
TAN-VAE (ImageNet training) & \textbf{27.78} & \underline{0.9542} & \textit{0.0222} & 0.8364 & 0.9236 \\
\bottomrule
\end{tabular}
\end{table*}

ImageNet adaptation should also be distinguished from ImageNet-only pretraining when interpreting released baselines.
For example, SD-VAE is trained on diverse image collections beyond ImageNet, while the released E2E-FLUX, E2E-SD3.5, and E2E-Qwen tokenizers use ImageNet to fine-tune existing pretrained VAEs with REPA-E~\cite{leng2025repae}.\footnote{Training histories are described in the \href{https://github.com/End2End-Diffusion/REPA-E}{official REPA-E releases}.}
Our public-baseline comparison therefore evaluates pretrained tokenizers under a common downstream recipe, while the comparison above isolates the choice of training data within TAN-VAE.

\subsection{Larger-Scale Text-to-Image Comparison}
\label{sec:benchmarking:kandinsky}
\label{sec:supp:large-scale}

We compare frozen tokenizers using a 2B-parameter text-to-image transformer based on the Kandinsky~5 architecture~\cite{arkhipkin2025kandinsky5}, trained from scratch on an internal research dataset.
Training includes square and rectangular images with a short side of 256 pixels.
All runs share the architecture and training recipe: AdamW with learning rate $10^{-4}$, a global batch of 2,048, and logit-normal noise with shift $4.63$.
We evaluate EMA weights at 250K steps using 25 sampling steps and CFG 5, with the FD reference subsets and feature extractors from \cref{sec:supp:evaluation}.

TAN-VAE leads on GenEval2 AM, GM, and FD-CLIP in this larger setup (\cref{tab:supp:large-scale}); FLUX.2-VAE and E2E-Qwen-Image-VAE achieve lower FD-DINOv2.

\subsection{Document Reconstruction on OmniDoc-TokenBench}
\label{sec:supp:omnidoc}

OmniDoc-TokenBench~\cite{zhang2026qwenimagevae2} tests whether tokenizers preserve small text in document images, complementing the natural-image reconstruction results.
We follow the benchmark's evaluation protocol at $256\times256$, measuring reconstruction quality with PSNR, SSIM, LPIPS, and rFID, and text preservation through OCR agreement between original and reconstructed images.
Higher NED scores indicate closer agreement between the text recognized in the original and reconstructed images.

TAN-VAE achieves the highest NED and lowest LPIPS among the 16 evaluated tokenizers (\cref{tab:supp:omnidoc}).
It also improves all five document-reconstruction metrics over the semantic-only and common-noise controls.
Broader-data training also improves text fidelity and perceptual reconstruction over the ImageNet-only variant, despite slightly lower PSNR and SSIM.

\subsection{Qualitative Examples and Evaluation Scope}
\label{sec:supp:qualitative}
\label{sec:supp:uncertainty}

\begin{figure*}[p]
\centering
\includegraphics[height=0.78\textheight]{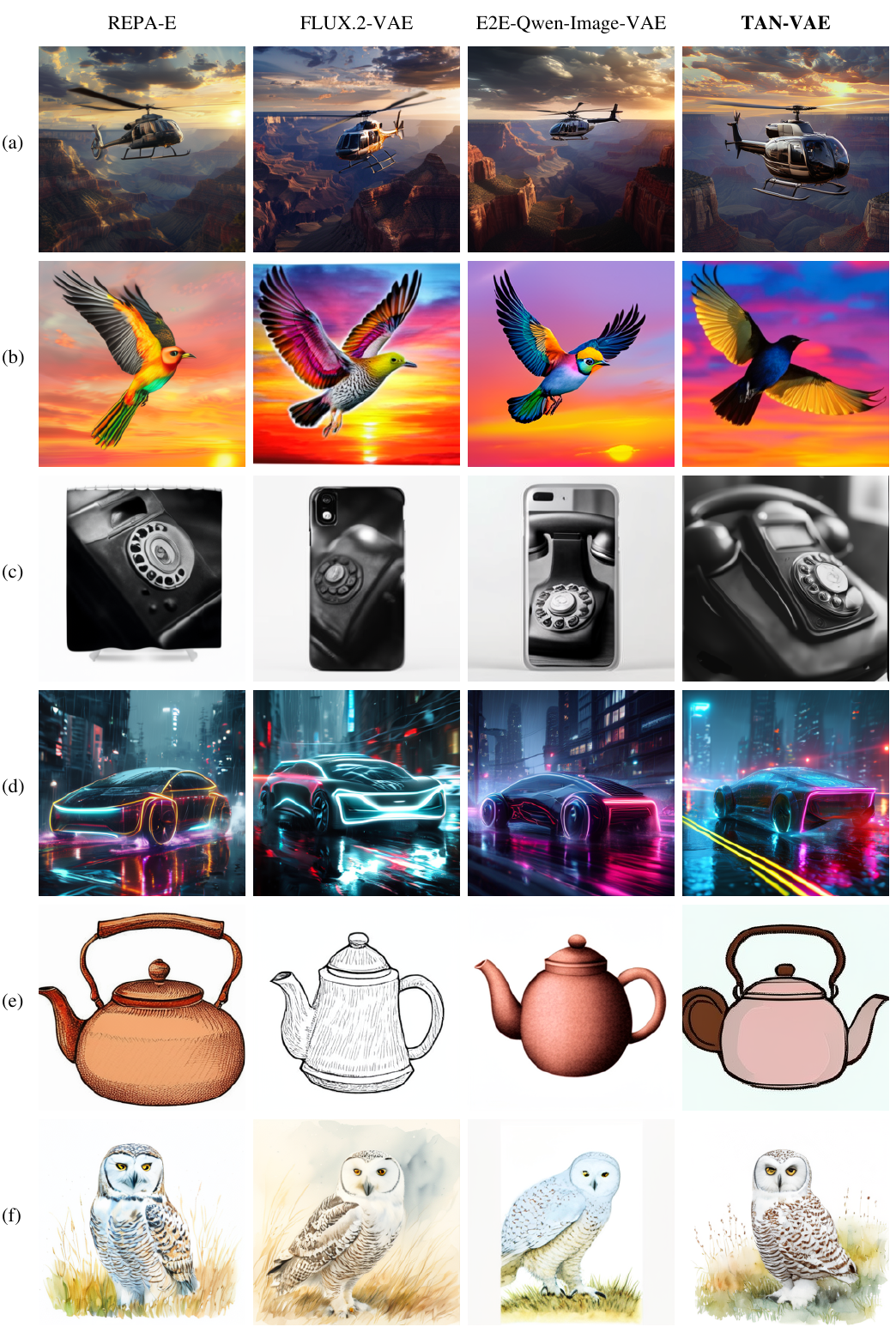}
\caption{\textbf{Randomly sampled generations from the larger text-to-image setup.}
Rows (a)--(f) show six prompts randomly sampled after filtering for recognizable scenes and outputs without visible watermarks or extraneous text across all four models; columns show REPA-E, FLUX.2-VAE, E2E-Qwen-Image-VAE, and TAN-VAE.
All generators use EMA weights at 250K training steps. Images are shown in full, without cropping.
\textbf{Prompts:}
(a) ``A helicopter flies over the Grand Canyon, dramatic sunset lighting, high detail, photorealistic, cinematic composition.''
(b) ``a bird flying over a colorful sunset with vibrant feathers and wings spread wide''
(c) ``a photo of a phone from the 1920s, vintage design, rotary dial, bakelite material, retro aesthetic, black and white photograph, classic telephone, mid-20th century style, high detail, realistic texture, soft lighting''
(d) ``A sleek, futuristic electric car with glowing neon lines, driving through a rain-soaked cyberpunk city at night.''
(e) ``an illustration of a teapot''
(f) ``a watercolor painting of a snowy owl standing in a grassy field''}
\label{fig:supp:large-scale-samples}
\end{figure*}

The paired examples in \cref{fig:teaser} compare TAN-VAE and FLUX.2-VAE using the same COCO prompts and sampling settings.
\Cref{fig:supp:large-scale-samples} shows six randomly sampled examples from the four 2B generators in \cref{sec:supp:large-scale}, allowing comparison of object appearance, composition, and visual coherence.
We sample without replacement from a subset with straightforward, recognizable scenes and no visible watermarks or extraneous text in any of the four models' outputs.
Each row retains all four models' unedited outputs for the same sampled prompt.

